\documentclass[manuscript, screen]{acmart}
\usepackage{makecell}
\usepackage{subfig}
\usepackage{multirow}
\usepackage{cleveref}
\usepackage{xcolor}
\usepackage{CJKutf8}

\definecolor{Blue}{RGB}{0,0,255}
\definecolor{Orange}{RGB}{255,140,0}
\definecolor{Cyan}{RGB}{0,166,184}
\definecolor{Magenta}{RGB}{255,0,255}
\definecolor{Green}{RGB}{0,176,0}
\definecolor{Red}{RGB}{255,0,0}
\AtBeginDocument{%
  }

\renewcommand\footnotetextcopyrightpermission[1]{}

\acmJournal{TALLIP}

\begin{document}

\title[KU\textsuperscript{2}OCR]{KU\textsuperscript{2}OCR: Efficient OCR for Historical Japanese Books}

\author{Rui-Yang Ju}
\email{jryjry1094791442@gmail.com}
\orcid{0000-0003-2240-1377}
\affiliation{%
  \institution{Graduate School of Informatics, Kyoto University}
  \city{Kyoto}
  \country{Japan}
}

\author{Hirotaka Kameko}
\email{kameko@i.kyoto-u.ac.jp}
\orcid{0000-0001-9844-6198}
\author{Kazuma Hashimoto}
\email{hashimoto.kazuma.2n@kyoto-u.ac.jp}
\orcid{0009-0005-4382-7176}
\author{Kohei Yamashita}
\email{yamashita.kohei.8j@kyoto-u.ac.jp}
\orcid{0009-0005-4544-7230}
\author{Shinsuke Mori}
\email{forest@i.kyoto-u.ac.jp}
\orcid{0000-0001-8596-8667}
\affiliation{%
  \institution{Academic Center for Computing and Media Studies, Kyoto University}
  \city{Kyoto}
  \country{Japan}
}

\renewcommand{\shortauthors}{Ju et al.}

\begin{abstract}
Optical character recognition (OCR) can transcribe Kuzushiji, the cursive forms of Japanese writing found in historical books, into machine-readable text.
Differences in annotation granularity hinder the joint use of publicly available Kuzushiji OCR datasets for training.
This work presents KU\textsuperscript{2}OCR, a Kuzushiji OCR system trained using character- and line-level annotations from different datasets.
To leverage line-level annotations, character-level pseudo-labels are generated through character localization using a region score network, count matching, transcription alignment, and quality filtering.
The proposed training-free algorithm predicts reading order through geometry-based text block segmentation and column clustering.
Given ground-truth character bounding boxes, this algorithm achieved a mean reading-order character error rate (CER) of 1.93\% across five folds, compared with 3.06\% for Adaptive Column Clustering (AdaCC).
On the National Diet Library (NDL) test set, fine-tuning reduced the end-to-end CER of KU\textsuperscript{2}OCR from 52.30\% to 46.69\%, compared with 62.61\% for NDLkotenOCR-Lite and 52.37\% for Honkoku-OCR.
On the same CPU, fine-tuned KU\textsuperscript{2}OCR achieved an average inference latency of 722.08~ms per page, compared with 971.52~ms for NDLkotenOCR-Lite and 42,947.06~ms for Honkoku-OCR.
The project page is available at \url{https://ruiyangju.github.io/KU2OCR}.
\end{abstract}





\maketitle

\section{Introduction}
Kuzushiji is a collective term for the cursive forms of Japanese writing found in historical books~\cite{hashimoto2017kuzushiji}.
Writers could combine several strokes of a kanji\footnote{Kanji are logographic characters adapted from the Chinese writing system.} character in a single brush movement or extend the final stroke of one kana\footnote{Kana comprise hiragana and katakana, two syllabaries whose characters generally represent sound units called morae.} character into the next character~\cite{NIJL2018Kuzushiji}.
As writing conventions and school curricula changed during the Meiji period, familiarity with these cursive forms declined.
Today, most Japanese readers need specialized training to read Kuzushiji~\cite{hashimoto2017kuzushiji}.

Digital collections provide access to images of historical books~\cite{nijl2023kokusho}, but readers unfamiliar with Kuzushiji typically rely on a specialist's transcription to read them.
Optical character recognition (OCR) can transcribe Kuzushiji in these page images into machine-readable text for downstream applications such as machine translation, text summarization, and information retrieval~\cite{nguyen2021survey}.
However, Kuzushiji OCR remains challenging.
As shown in Appendix~\ref{apx:vlm}, the existing GPT models yielded character error rates (CERs) exceeding 70\% when applied directly to historical page images.

\begin{figure}[t]
\centering
\includegraphics[width=\linewidth]{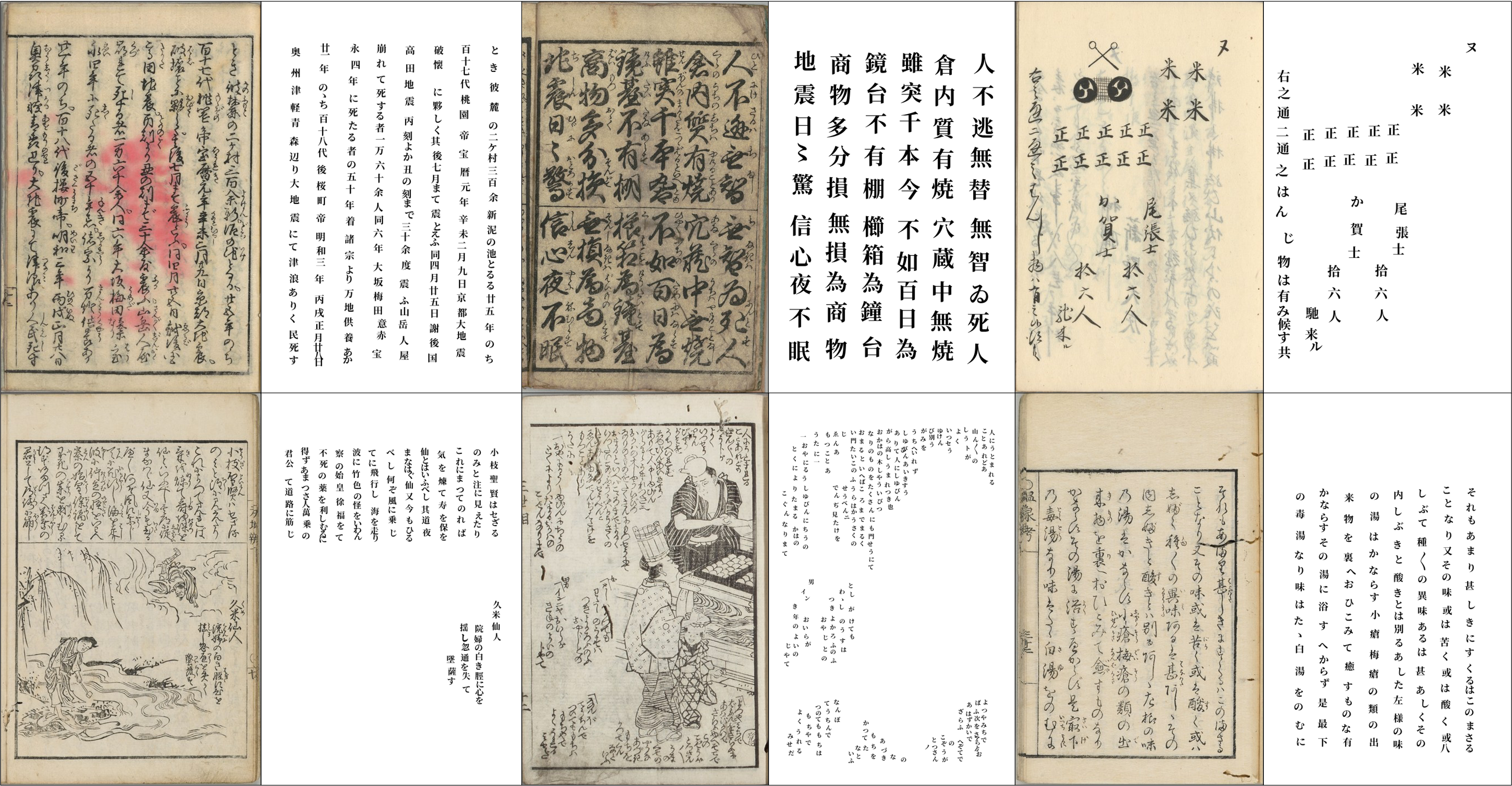}
\caption{Examples of variation in page layout, writing style, and visual interference across historical Japanese books.
Each pair shows the original page on the left and the transcription from KU\textsuperscript{2}OCR on the right.
The transcribed text follows the layout of the page.}
\label{fig:intro}
\end{figure}

Transcribing historical books with OCR requires both character recognition and reading-order prediction.
Page degradation and contamination can hinder character recognition~\cite{ju2026dkds}, as illustrated by the red ink overlying the text in the upper-left example of Fig.~\ref{fig:intro}.
In conventional vertical text, readers proceed from top to bottom within each column and from right to left across columns~\cite{clanuwat2019kuronet}.
In the lower-middle example of Fig.~\ref{fig:intro}, an illustration divides the text into distinct text blocks.
Even if an OCR system recognizes every character correctly, sorting all columns on the page from right to left can interleave columns from different text blocks~\cite{lamb2021predicting}.
To address these challenges, we can use training data from different collections to expand the range of layouts, character forms, and classes available to the OCR system.

Publicly available Kuzushiji OCR datasets~\cite{codh2019japanese,hi2023kuzushiji,ndl2024minhon} differ in annotation type and granularity.
The Kuzushiji dataset from the Center for Open Data in the Humanities (CODH)~\cite{codh2019japanese} pairs each character bounding box on an annotated page with its Unicode label, supporting both character detection and classification.
The Historiographical Institute (HI) at the University of Tokyo provides labeled character patches~\cite{hi2023kuzushiji}.
The National Diet Library (NDL)~\cite{ndl2024minhon} provides line-level bounding boxes paired with reference transcriptions from the Minna de Honkoku project~\cite{kano2025minna}.
Each transcription specifies the character sequence in the line, but the dataset lacks character-level bounding boxes.

Training a character detector requires character bounding boxes, whereas training a character classifier requires a label for each character patch.
Using line-level transcriptions to train a character-based OCR system for historical Japanese pages therefore requires aligning each transcribed character with its spatial location in the text-line crop.
For example, a ten-character transcription provides ten character labels in reading order, but dividing the text-line crop into ten equal segments may split a large character or place two smaller characters within a single segment.

We present the KU\textsuperscript{2}OCR system\footnote{KU\textsuperscript{2} denotes KU~$\times$~KU, representing Kyoto University (KU) and Kuzushiji.}, a character-based OCR system trained on data from CODH, HI, and NDL to transcribe historical pages.
To derive character-level supervision from NDL text-line crops, we employ a region score network (RSN) to predict region score maps, from which candidate character bounding boxes are extracted through marker-controlled watershed segmentation~\cite{vincent1991watersheds}.
When the number of detected boxes matches the number of transcribed characters, we establish a correspondence by aligning the boxes with the transcribed characters in reading order.

However, an exact count match does not guarantee accurate character localization or box-to-character alignment, as missed characters and spurious detections may offset each other.
We therefore introduce a quality filtering procedure that assesses boundary and stroke integrity, geometric consistency, visual and response consistency, and transcription consistency.
Only text lines that pass quality filtering are retained for pseudo-label generation.
The resulting character bounding boxes provide localization supervision for detector fine-tuning, while the corresponding character patches and assigned labels provide classification supervision for classifier fine-tuning.

The main contributions of this work are summarized as follows:
\begin{itemize}
\item[(a)] Introduce a training pipeline for character-based Kuzushiji OCR of historical Japanese pages that combines character-level supervision from the CODH and HI datasets with line-level supervision from the NDL dataset.
\item[(b)] Propose a method for generating character-level pseudo-labels from transcribed lines. 
A region score network locates candidate characters. 
When the detected and transcribed character counts match, we pair boxes with labels in reading order and retain only lines that pass quality filtering for detector and classifier fine-tuning.
\item[(c)] Propose a training-free algorithm that uses bounding-box geometry to identify text blocks, group characters into columns within each block, and predict the reading order of recognized characters in complex layouts.
\item[(d)] Present KU\textsuperscript{2}OCR, a Kuzushiji OCR system that supports CPU-only inference.
On the NDL test set, it achieved lower CER and mean inference latency than both open-weight CPU-based systems evaluated on the same CPU.
\end{itemize}

\section{Related Work}
\subsection{Kuzushiji OCR Systems}
Several Kuzushiji OCR systems have been developed for public use.
Introduced in 2019, KuroNet~\cite{clanuwat2019kuronet,lamb2020kuronet} jointly detects and classifies Kuzushiji characters.
Its residual U-Net~\cite{ronneberger2015u} processes an entire page in a single pass, using page-level visual context to predict each character's location and identity without prior line segmentation.

CODH's mobile application miwo~\cite{clanuwat2021miwo} overlays recognized characters on the page image and allows readers to correct the transcription.
TOPPAN's mobile application Komonjo Camera~\cite{toppan2023fuminoha} uses separate OCR engines for handwritten and printed documents.
Users can select either the entire image or a specific region for transcription.

NDL developed NDLkotenOCR~\cite{kiyonori2023enhancing} to transcribe digitized historical books.
The system uses Cascade Mask R-CNN~\cite{he2017mask,cai2019cascade} to detect text lines and a modified TrOCR model~\cite{li2023trocr} to recognize the text within each line.
A separate module determines the reading order of the transcribed lines.
NDLkotenOCR-Lite~\cite{toru2024development} uses RTMDet~\cite{lyu2022rtmdet} for layout analysis, PARSeq~\cite{bautista2022scene} for line-level text recognition, and the reading-order module from NDLkotenOCR version~3.

Honkoku-OCR~\cite{hashimoto2026honkoku} adopts the RTMDet model~\cite{lyu2022rtmdet} from NDLkotenOCR-Lite~\cite{toru2024development} for text-line detection and uses XY-Cut~\cite{ha1995recursive} for reading-order prediction.
For text-line recognition, it employs an encoder--decoder architecture comprising a ConvNeXt V2 encoder~\cite{woo2023convnext} and a RoBERTa decoder~\cite{liu2019roberta}.

The Center for Integrated Japanese Studies (CIJS) at Tohoku University released Qwen3.5-2B-Kuzushiji-OCR~\cite{cijs2026kuzushiji}, a vision-language model (VLM) for Kuzushiji OCR.
CIJS developed the model by fine-tuning all parameters of Qwen3.5-2B~\cite{qwen2026qwen35} on approximately 20,400 pages from NDL minhon-v2~\cite{ndl2024minhon} and 3,500 pages from the Kaggle Kuzushiji dataset~\cite{kitamoto2020kaggle}.

\subsection{Kuzushiji Recognition Models}
In addition to page-level OCR systems, researchers have developed classifiers for individual Kuzushiji characters.
In 2019, CODH introduced KogumaNet~\cite{codh2019kogumanet}, a character classifier based on MobileNetV2~\cite{sandler2018mobilenetv2}.
Its browser-based interface allowed users to select a character on a digitized page and view its predicted label.
In 2024, Imajuku and Clanuwat introduced Metom~\cite{imajuku2024metom}, a Vision Transformer~\cite{dosovitskiy2021an} that ranks candidate labels for each character patch.
Its training class set comprised the 2,703 character classes with at least five instances each in the CODH dataset.
Introduced in 2026, Soramaru~\cite{hashimoto2026soramaru} is a ConvNeXt-Tiny~\cite{liu2022convnet} classifier that supports 3,673 character classes.
It was trained on character patches from the Kaggle Kuzushiji dataset~\cite{kitamoto2020kaggle} and labeled character patches from HI~\cite{hi2023kuzushiji}.

Le \emph{et al.}~\cite{le2019human} used an attention-based encoder--decoder~\cite{le2019recognition} for line-level text recognition.
The model located the start of each line, recognized its characters sequentially, and shifted its attention to the start of the next line.
Le~\cite{le2020automated} subsequently extended this approach from multiline images to full pages.
Training combined random text-line erasure for data augmentation with a curriculum that progressively increased the number of lines per page.

\subsection{Reading-Order Prediction Methods}
Lamb \emph{et al.}~\cite{lamb2021predicting} treated reading-order prediction as a separate task and compared three methods for ordering characters at known positions.
Simple-Rules used a fixed distance threshold to determine when to advance to the next column, whereas Adaptive-Rules based this decision on character sizes and spacing on each page.
Deep-AR extracted visual features at annotated character positions and used a recurrent neural network to predict the next position in the sequence.
Ju \emph{et al.}~\cite{ju2026multistage} incorporated Adaptive Column Clustering (AdaCC), a training-free reading-order algorithm, into a multistage Kuzushiji OCR system.
AdaCC determined a horizontal distance threshold from the mean character width on each page and used it to group characters into columns.
It then ordered columns from right to left and characters within each column from top to bottom.
Tang \emph{et al.}~\cite{tang2026sakana} studied historical Japanese letters written in kana using \emph{chirashigaki}, a style in which characters of varying sizes are scattered across the page.
Guided by expert-defined reading rules, their system generated programs for ordering character boxes and refined them through beam search. 

\section{Methodology}
KU\textsuperscript{2}OCR detects characters, classifies the character patches, and orders the recognized characters on the page.
After training the base detector and classifier, we use a separate RSN to generate character-level pseudo-labels from NDL line-level annotations for fine-tuning both models.
The RSN is used only during training.

\subsection{Base Model Training}
\begin{figure}[t]
\centering
\includegraphics[width=\linewidth]{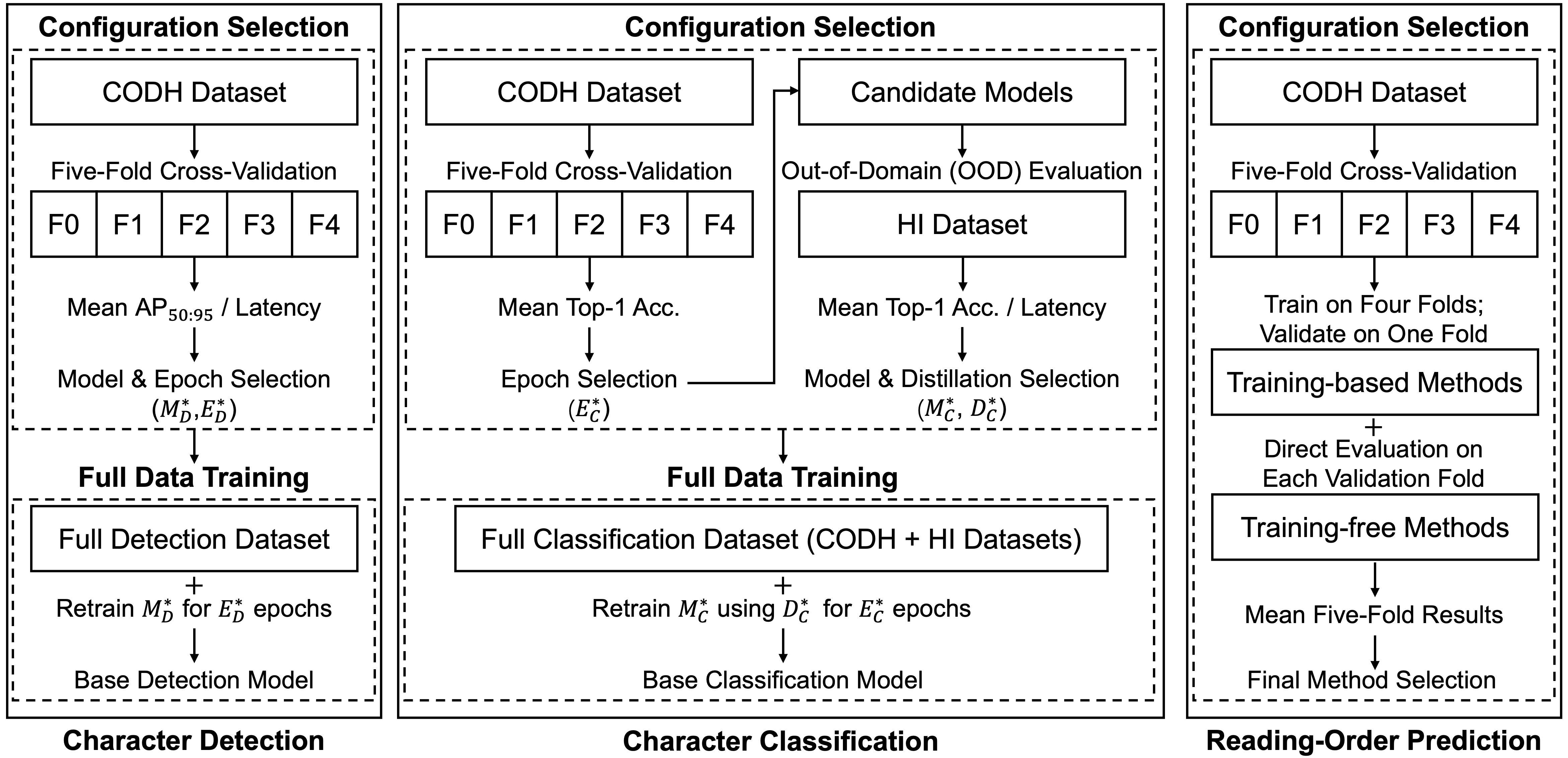}
\caption{Component selection and base model training for KU\textsuperscript{2}OCR.
We compared candidate detectors and classifiers across five book-disjoint folds of the CODH dataset and further evaluated the classifiers on the HI dataset.
We trained the selected detector on all 5,409 CODH pages and the selected classifier on character patches from both the CODH and HI datasets.
For the reading-order algorithm, we compared training-based and training-free methods across the five folds using ground-truth character bounding boxes.}
\label{fig:pipeline}
\end{figure}

As shown in Fig.~\ref{fig:pipeline}, we compared candidate detectors and classifiers across five book-disjoint folds of the CODH dataset~\cite{codh2019japanese} and further evaluated the classifiers on the HI dataset~\cite{hi2023kuzushiji}.

\subsubsection{Character Detection}
Since character classification was performed separately, we assigned all annotated characters to a single class for detection.
We trained the selected detector from scratch on all 5,409 CODH pages using a combination of bounding-box regression loss, distribution focal loss, and binary cross-entropy loss~\cite{jocher2023yolov8}.

\subsubsection{Character Classification}
Let $\mathcal{C}_{\mathrm{CODH}}$ and $\mathcal{C}_{\mathrm{HI}}$ denote the sets of character classes in the CODH~\cite{codh2019japanese} and HI~\cite{hi2023kuzushiji} datasets, respectively.
The base classifier predicts a Unicode label from the combined set of character classes, $\mathcal{C}_{\mathrm{Base}} = \mathcal{C}_{\mathrm{CODH}} \cup \mathcal{C}_{\mathrm{HI}}$.
During model selection, we trained candidate classifiers on the CODH dataset using $\mathcal{C}_{\mathrm{CODH}}$ as the output class set.
We then trained the selected student model on character patches from both the CODH and HI datasets with additional supervision from a frozen teacher.
Since the teacher's set of character classes $\mathcal{C}_{T}$ is a subset of $\mathcal{C}_{\mathrm{Base}}$, we aligned the student and teacher logits by Unicode label and computed the distillation loss only over $\mathcal{C}_{T}$.

Let $\mathcal{B}$ denote the set of sample indices in a training batch and $y_i$ the ground-truth label of sample $i$.
We define $\mathcal{B}_T = \{i \in \mathcal{B} \mid y_i \in \mathcal{C}_T\}$ as the subset of indices whose corresponding labels belong to the teacher's set of character classes.
With knowledge distillation (KD), we minimize the classification loss as follows:
\begin{equation*}
\mathcal{L}_{\mathrm{cls}} = \mathcal{L}_{\mathrm{CE}} + \lambda_{\mathrm{KD}}\mathcal{L}_{\mathrm{KD}},
\end{equation*}
where $\mathcal{L}_{\mathrm{CE}}$ is the cross-entropy loss computed over all student classes for every sample in $\mathcal{B}$, and $\lambda_{\mathrm{KD}}$ controls the contribution of the distillation loss.
For $\mathcal{B}_T \neq \emptyset$, we compute $\mathcal{L}_{\mathrm{KD}}$ from the teacher and student logits aligned over $\mathcal{C}_T$ and average the loss over all samples in $\mathcal{B}_T$.
Otherwise, we set $\mathcal{L}_{\mathrm{KD}} = 0$.

\subsection{Reading-Order Prediction}
Sorting columns across an entire page can interleave text from distinct text blocks.
Our training-free algorithm uses bounding-box geometry to partition the page into text blocks, group characters into columns within each block, and determine the reading order of recognized characters.
AdaCC~\cite{ju2026multistage} uses a single grouping threshold based on the mean character width across the page, whereas our algorithm determines a threshold for each block based on its median character width.
Let $\{(b_i,\hat{c}_i)\}_{i=1}^{N}$ denote the $N$ character instances provided to the reading-order algorithm, where $\hat{c}_i$ is the predicted character label and $b_i=(x_i,y_i,w_i,h_i)$ is the corresponding bounding box.
Each bounding box is defined by its upper-left coordinates $(x_i,y_i)$, width $w_i$, and height $h_i$.
Its center coordinates are given by $(u_i,v_i)=\left(x_i+\frac{w_i}{2},y_i+\frac{h_i}{2}\right)$.

\subsubsection{Adaptive Text Block Segmentation}
We project the character bounding boxes onto the vertical axis and merge overlapping intervals to obtain disjoint text bands.
Let $[a_k,d_k]$ denote the vertical extent of the $k$-th band in top-to-bottom order, and let $g_k=a_{k+1}-d_k$ denote the vertical gap between consecutive bands.
To distinguish gaps between text blocks from ordinary inter-character spacing, we define the adaptive threshold as follows:
\begin{equation*}
\tau_{\mathrm{b}} =
\begin{cases}
\max(\alpha\tilde{h},\,\tilde{g}+\beta\,\mathrm{MAD}_g),
& |\mathcal{G}|\geq 3,\\
\alpha\tilde{h}, & \text{otherwise},
\end{cases}
\end{equation*}
where $\tilde{h}$ is the median character height on the page and $\mathcal{G}$ is the multiset of observed vertical gaps.
For $|\mathcal{G}|\geq 3$, the median and median absolute deviation (MAD) are defined as $\tilde{g}=\operatorname{median}_{g\in\mathcal{G}}g$ and $\mathrm{MAD}_g=\operatorname{median}_{g\in\mathcal{G}}|g-\tilde{g}|$, respectively.
The coefficients $\alpha$ and $\beta$ scale the median character height and the MAD, respectively.

We place a candidate boundary at the midpoint of each gap satisfying $g_k>\tau_{\mathrm{b}}$.
Since large gaps can also occur within a column, we validate each candidate boundary by comparing the horizontal extents, column alignment, and relative character sizes of the text blocks on either side.
We merge adjacent text blocks when these geometric features indicate that a column extends across the candidate boundary.

We also identify recurring structures such as table-like layouts by comparing band heights, inter-band spacing, horizontal extents, character counts, and column alignment.
We treat each band in a recurring geometric pattern as a separate text block unless a column spans adjacent bands.
To detect similar patterns within larger text blocks, we recursively evaluate horizontal and vertical cuts through whitespace.
We traverse the resulting text blocks from top to bottom after a horizontal cut and from right to left after a vertical cut.

\subsubsection{Block-wise Column Clustering}
Let $\mathcal{I}_b$ denote the set of character indices in text block $b$.
For each block, we define the horizontal distance threshold $\tau_{\mathrm{c}}^{(b)}$ for column clustering as follows:
\begin{align*}
\tau_{\mathrm{c}}^{(b)} &= \gamma\tilde{w}_b,\\
\tilde{w}_b &= \operatorname{median}_{i\in\mathcal{I}_b} w_i,
\end{align*}
where $\tilde{w}_b$ is the median character width in block $b$ and $\gamma$ is a scaling factor.

Within each block, we process characters in decreasing order of their horizontal center coordinates $u_i$.
We initialize the first column with the rightmost character.
Let $K$ denote the current number of columns and $\mathcal{I}_{b,j}$ the set of character indices assigned to column $j$ in block $b$.
For each subsequent character $i$, we identify the index $j^*$ of the nearest column:
\begin{align*}
j^* &= \operatorname*{arg\,min}_{1\leq j\leq K}
\left|u_i-\tilde{u}_{b,j}\right|,\\
\tilde{u}_{b,j} &= \operatorname{median}_{k\in\mathcal{I}_{b,j}} u_k,
\end{align*}
where $\tilde{u}_{b,j}$ denotes the median horizontal center coordinate of the characters in column $j$ of block $b$.

We determine the column assignment for character $i$ as follows:
\begin{equation*}
j_i =
\begin{cases}
j^*, & \left|u_i-\tilde{u}_{b,j^*}\right|
\leq \tau_{\mathrm{c}}^{(b)},\\
K+1, & \text{otherwise}.
\end{cases}
\end{equation*}
If $j_i=K+1$, we initialize a new column with character $i$ and increment $K$ by one.
After each assignment, we update $\tilde{u}_{b,j_i}$.
We then sort columns in decreasing order of $\tilde{u}_{b,j}$ and characters within each column in increasing order of $v_i$.

Finally, we traverse the text blocks in the order determined during segmentation, preserving the reading order within each block.
This yields a permutation $\pi$ of the $N$ character indices.
We obtain the page transcription by concatenating the predicted character labels according to $\pi$ as follows:
\begin{equation*}
\hat{\mathcal{T}} =
\hat{c}_{\pi(1)}\hat{c}_{\pi(2)}\cdots\hat{c}_{\pi(N)}.
\end{equation*}

\begin{figure}[t]
\centering
\includegraphics[width=\linewidth]{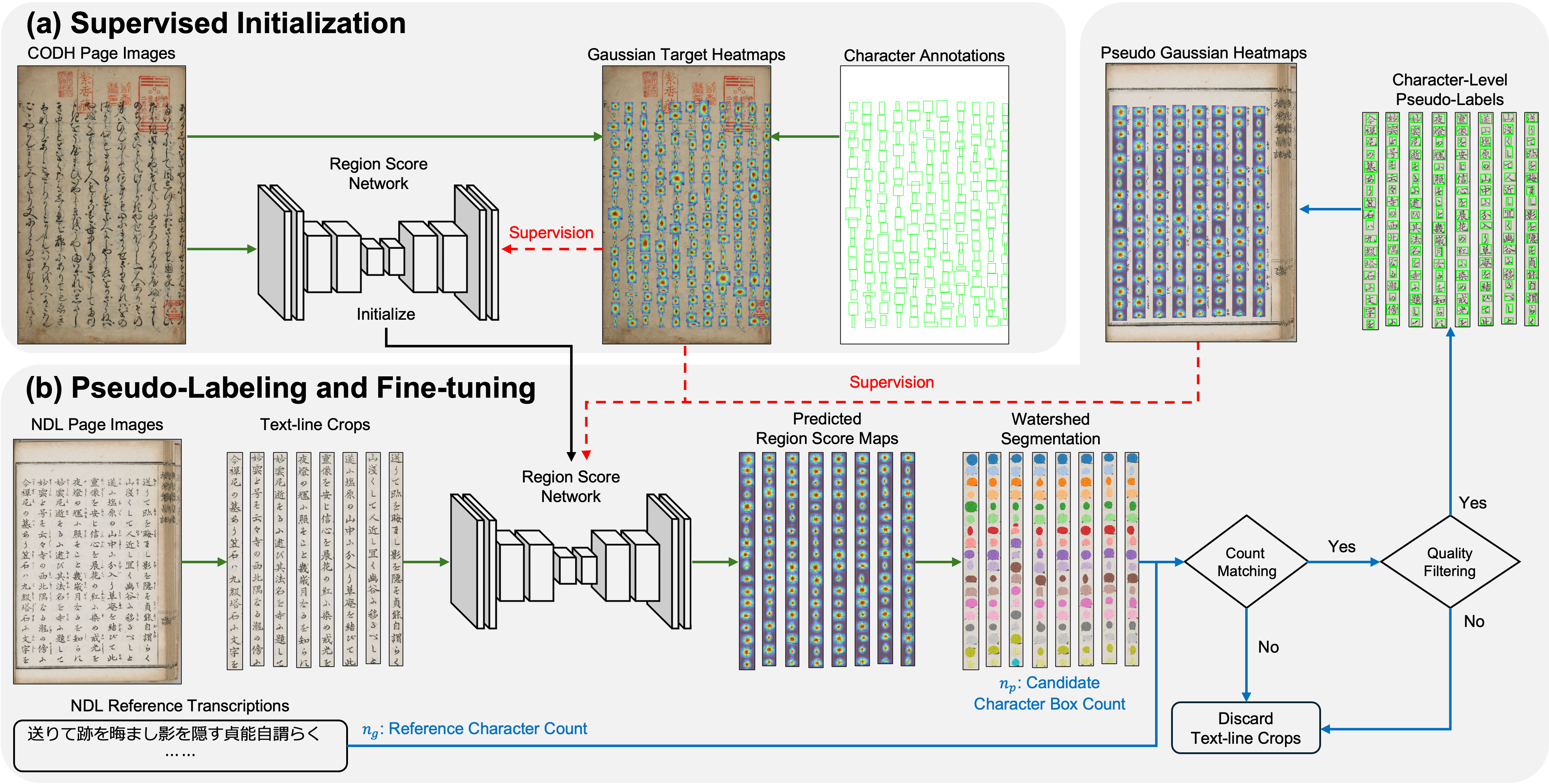}
\caption{Two-stage training of the RSN.
(a) Supervised initialization using Gaussian target heatmaps derived from CODH character annotations.
(b) Character-level pseudo-label generation from NDL text-line crops through character localization, count matching, and quality filtering, followed by RSN fine-tuning with CODH data replay.
{\color{green}Green} arrows indicate data processing, {\color{red}red} dashed arrows indicate training supervision, \textbf{black} arrows indicate weight initialization, and {\color{blue}blue} arrows indicate pseudo-label generation.}
\label{fig:region_train}
\end{figure}

\subsection{Region Score Network}
Inspired by the Gaussian region score maps used in~\cite{baek2019character,baek2020character}, we use the RSN to predict a heatmap of character locations.
Fig.~\ref{fig:region_train} illustrates the two-stage training procedure.
We first trained the network using target heatmaps generated from CODH character bounding boxes~\cite{codh2019japanese}.
We then applied the network to transcribed text-line crops from the NDL training set~\cite{ndl2024minhon} and generated new target heatmaps from the selected predicted bounding boxes.
We fine-tuned the network on these NDL samples with replay of CODH training data.
Finally, we applied the fine-tuned network to the same NDL text-line crops to generate training samples for the character detector and classifier.

\subsubsection{Network Architecture}
The RSN adopts a fully convolutional encoder--decoder architecture with a ResNet-50~\cite{he2016deep} encoder.
At each scale, the decoder combines upsampled features with encoder features through skip connections. 
Its single-channel score map has half the input height and width and encodes character locations independently of class.

\subsubsection{Gaussian Target Generation}
Following the character region representation used in CRAFT~\cite{baek2019character}, we place a two-dimensional Gaussian at the center of each character bounding box.
For an image point $\mathbf{p}=(x,y)$, we define its normalized coordinates relative to bounding box $b_i$ as $\xi_i=\frac{x-x_i}{w_i}$ and $\eta_i=\frac{y-y_i}{h_i}$.
We define the Gaussian target $G_i(\mathbf{p})$ for character $i$ as follows:
\begin{equation*}
G_i(\mathbf{p}) =
\begin{cases}
\displaystyle
\exp\left(
-\frac{(\xi_i-0.5)^2+(\eta_i-0.5)^2}{2\sigma^2}
\right), & \mathbf{p}\in b_i,\\
0, & \text{otherwise},
\end{cases}
\end{equation*}
where $\sigma$ controls the spread of the Gaussian in normalized box coordinates.
We construct the target heatmap by taking the pointwise maximum over all $N$ character targets as follows:
\begin{equation*}
Y(\mathbf{p})=\max_{1\leq i\leq N}G_i(\mathbf{p}).
\end{equation*}
Appendix~\ref{apx:heatmap_gt} presents examples of Gaussian target heatmaps generated from CODH character bounding boxes.

\subsubsection{Training Objective}
To address the imbalance between character and background pixels, we train the RSN using mean squared error (MSE) with online hard example mining (OHEM).
Let $S(\mathbf{p})$ denote the predicted region score at pixel $\mathbf{p}$, and let $\mathcal{P}$ and $\mathcal{N}$ denote the sets of valid positive and negative pixels, respectively.
We exclude padded regions and partially visible characters from supervision.
From $\mathcal{N}$, we select a subset $\mathcal{N}_{\mathrm{h}}$ containing the negative pixels with the largest squared prediction errors.
We compute the MSE separately for positive and selected negative pixels and define the total region loss as follows:
\begin{equation*}
\mathcal{L}_{\mathrm{region}} = \frac{1}{|\mathcal{P}|} \sum_{\mathbf{p}\in\mathcal{P}} \left(S(\mathbf{p})-Y(\mathbf{p})\right)^2 + \frac{1}{|\mathcal{N}_{\mathrm{h}}|} \sum_{\mathbf{p}\in\mathcal{N}_{\mathrm{h}}} \left(S(\mathbf{p})-Y(\mathbf{p})\right)^2.
\end{equation*}
If either $\mathcal{P}$ or $\mathcal{N}_{\mathrm{h}}$ is empty, we omit the corresponding loss term.

\subsubsection{Domain Adaptation}
We applied the RSN trained on CODH to text-line crops from the NDL training set and used watershed segmentation~\cite{vincent1991watersheds} to extract candidate character bounding boxes from the predicted region score maps.
For lines that satisfied count matching and passed quality filtering, we generated Gaussian target heatmaps from the retained bounding boxes.
We restricted supervision to reliable character regions and background pixels by masking uncertain regions.
We fine-tuned the network on the resulting NDL samples with replay of annotated CODH data.

\begin{figure}[t]
\centering
\includegraphics[width=\linewidth]{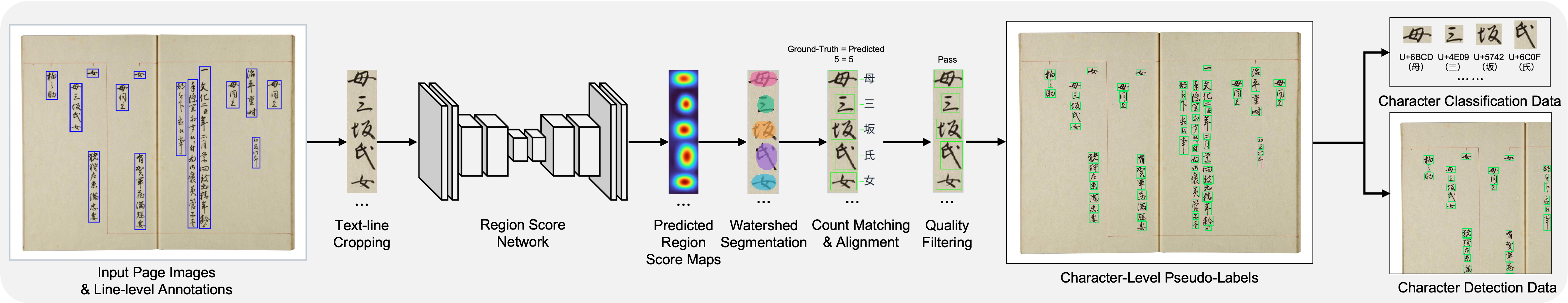}
\caption{Character-level pseudo-label generation from NDL line-level annotations~\cite{ndl2024minhon}.
The fine-tuned RSN predicts a region score map for each text-line crop of the page.
Watershed segmentation, count matching, transcription alignment, and quality filtering yield pseudo-labeled training data for character detection and classification.}
\label{fig:region_infer}
\end{figure}

\subsection{Character-Level Pseudo-Label Generation}
As shown in Fig.~\ref{fig:region_infer}, we apply the fine-tuned RSN to NDL training text-line crops to generate character-level pseudo-labels.

\subsubsection{Watershed Segmentation}
We use marker-controlled watershed segmentation~\cite{vincent1991watersheds} to separate character regions in each predicted region score map.
We first smooth the score map and identify prominent local maxima as candidate character centers.
We suppress redundant maxima based on their proximity, the spatial extent of their responses, and the depth of the intervening score valleys.
The remaining maxima serve as markers for watershed segmentation on the negated score map.
To accommodate variations in response magnitude across characters, we define a local threshold for each segmented region as follows:
\begin{equation*}
\tau_i = q_i + \rho(a_i-q_i),
\end{equation*}
where $a_i$ denotes the peak score in region $i$, $q_i$ denotes the local background score, and $\rho$ controls the threshold relative to the local score range.
After thresholding, we retain the connected component containing its marker and use its bounding rectangle as the candidate character bounding box.
This procedure determines the number and locations of candidate boxes independently of the reference transcription.

\subsubsection{Count Matching}
For each text line, let $n_p$ denote the number of candidate character bounding boxes obtained through watershed segmentation and $n_g$ the number of characters in the reference transcription.
For $n_g>0$, we adapt the word-level confidence score of CRAFT~\cite{baek2019character} to the text-line level.
Before transcription alignment and quality filtering, we compute the count matching (CM) score as follows:
\begin{equation*}
\operatorname{CM}(n_p,n_g) =
\max\left(0,\,1-\frac{|n_p-n_g|}{n_g}\right).
\label{eq:count_match}
\end{equation*}
The score ranges from 0 to 1, with 1 indicating an exact count match.
Overcounts and undercounts of equal magnitude receive the same score for a given reference character count.
To quantify agreement between predicted and reference character counts, we report the proportion of text lines meeting or exceeding each CM threshold.

Only text lines with $\operatorname{CM}=1$ (i.e., $n_p=n_g>0$) proceed to transcription alignment.
We sort the candidate character bounding boxes along the writing direction and pair the $i$-th box with the $i$-th character in the reference transcription.
We then map the bounding boxes back to the original page coordinate system to obtain candidate character-level pseudo-labels, each comprising a bounding box and its corresponding Unicode label.
The resulting pseudo-labels are subsequently subjected to quality filtering.

\subsubsection{Quality Filtering}
A missed character and a spurious box can offset each other, resulting in an exact count match despite incorrect bounding boxes or character labels.
For quality filtering, we apply four checks to each line with $\operatorname{CM}=1$.
First, we check for truncated strokes and unreliable character regions that touch the crop boundary.
Second, we assess geometric consistency by examining character dimensions, aspect ratios, box overlap, inter-character spacing, and alignment along the writing direction.
Third, we check for excessive ink overflow and weak region score responses within candidate boxes.
Finally, we exclude lines with ambiguous box-to-character assignments or unresolved punctuation alignment.
We retain only lines that pass all four checks.

\subsection{Fine-Tuning with Character-Level Pseudo-Labels}
The character detector and classifier require different supervision during fine-tuning.
The detector requires bounding boxes for all characters within each training window, whereas the classifier requires only labeled character patches.

\subsubsection{Detection Sample Generation}
During detector training, unannotated characters may be incorrectly treated as background.
We extract overlapping windows from page images in the NDL training set.
We retain a window only if all annotated text lines intersecting it have reliable character-level pseudo-labels and its boundary does not intersect any character box interior.
We use the retained windows to fine-tune the detector with the same single-class detection objective used for base training on CODH.

\subsubsection{Classification Sample Generation}
We extract individual character patches using the retained bounding boxes and assign each patch its corresponding Unicode label through transcription alignment.
To accommodate additional character classes from NDL, we expand the output class set to $\mathcal{C}_{\mathrm{FT}} = \mathcal{C}_{\mathrm{Base}} \cup \mathcal{C}_{\mathrm{NDL}}$, where $\mathcal{C}_{\mathrm{NDL}}$ denotes the set of character classes represented in the pseudo-labeled NDL samples used for fine-tuning.
We retain the pretrained output-layer parameters for existing classes and randomly initialize those for new classes.
We then fine-tune the classifier using cross-entropy loss over $\mathcal{C}_{\mathrm{FT}}$.

\subsubsection{Source-Domain Replay}
During fine-tuning, we combine pseudo-labeled NDL samples with samples from the original training datasets through source-domain replay.
We use CODH pages for detector fine-tuning and character patches from both the CODH and HI datasets for classifier fine-tuning.
Let $N_t$ denote the number of target-domain samples per epoch and $r\in[0,1)$ the replay ratio, defined as the desired proportion of source-domain samples among all training samples in an epoch.
We determine the number of source-domain samples per epoch as follows:
\begin{equation*}
N_s = \operatorname{round}\left(\frac{r}{1-r}N_t\right).
\end{equation*}

\section{Experiments}
\subsection{Datasets}
Table~\ref{tab:dataset} summarizes the three datasets used to train and evaluate the KU\textsuperscript{2}OCR system and its components.

\subsubsection{CODH Dataset}
The CODH Kuzushiji Dataset~\cite{codh2019japanese} contains 6,151 page images from 44 historical Japanese books made available by the National Institute of Japanese Literature (NIJL) and partner institutions. 
We excluded 742 pages with low-quality annotations from detection training and evaluation, leaving 5,409 pages with 1,086,287 character boxes. 
For classification, we used the separately distributed collection of 1,086,326 character patches covering 4,328 classes.

\subsubsection{HI Dataset}
The HI dataset~\cite{hi2023kuzushiji} contains 325,261 individual character patches spanning 5,896 classes.

\subsubsection{NDL Dataset}
The NDL dataset~\cite{ndl2024minhon} contains transcriptions from versions~1 and~2 of the Minna de Honkoku project.
The original release does not provide a predefined training and test split.
We adopted a publicly available page-level split and its accompanying curated image archive~\cite{kwadraten2026minhon}, in which image widths are capped at 1,080 pixels.
The training set comprises 18,276 pages with line-level annotations, while the test set comprises 2,053 pages with reference transcriptions.
Although the training and test sets are page-disjoint, pages from the same book may appear in both sets.

\begin{table}[t]
\centering
\caption{Overview of the datasets and their usage.
\emph{Characters} denotes the number of character patches for CODH and HI and transcribed characters for NDL.
\emph{Det.}, \emph{Cls.}, \emph{Ext.}, \emph{Ord.}, \emph{RSN}, and \emph{OCR} denote character detection, character classification, patch extraction, reading-order prediction, region score network training and adaptation, and end-to-end OCR evaluation, respectively.}
\setlength{\tabcolsep}{8.4pt}
\begin{tabular}{@{}llrrrcccccc@{}}
\toprule
\textbf{Dataset} & \textbf{Split} & \textbf{Pages} & \textbf{Characters} & \textbf{Classes} & \textbf{Det.} & \textbf{Cls.} & \textbf{Ext.} & \textbf{Ord.} & \textbf{RSN} & \textbf{OCR} \\
\midrule
CODH~\cite{codh2019japanese} & Total & 5,409 & 1,086,326 & 4,328 & \checkmark & \checkmark & \checkmark & \checkmark & \checkmark & \\
\midrule
HI~\cite{hi2023kuzushiji} & Total & -- & 325,261 & 5,896 & & \checkmark & & & & \\
\midrule
\multirow{3}{*}{NDL~\cite{ndl2024minhon}}
& Total & 20,329 & 4,475,890 & 5,696 & & & & & & \\
& Train & 18,276 & 4,023,287 & 5,627 & \checkmark & \checkmark & & & \checkmark & \\
& Test & 2,053 & 452,603 & 3,983 & & & & & & \checkmark \\
\bottomrule
\end{tabular}
\label{tab:dataset}
\end{table}

\begin{table}[t]
\centering
\caption{Five-fold cross-validation splits of the CODH dataset.
\emph{Boxes}, \emph{Classes}, and \emph{Characters} denote the numbers of bounding boxes, distinct character classes, and character patches, respectively.
All classifiers use the full set of 4,328 output classes across all folds.}
\setlength{\tabcolsep}{5.6pt}
\begin{tabular}{@{}lrrrrrrrrrr@{}}
\toprule
\multirow{2}{*}{\textbf{Fold}} & \multicolumn{5}{c}{\textbf{Training Set}} & \multicolumn{5}{c}{\textbf{Validation Set}} \\
\cmidrule(lr){2-6} \cmidrule(l){7-11}
& \textbf{Books} & \textbf{Pages} & \textbf{Boxes} & \textbf{Classes} & \textbf{Characters} & \textbf{Books} & \textbf{Pages} & \textbf{Boxes} & \textbf{Classes} & \textbf{Characters} \\
\midrule
0 & 35 & 4,335 & 867,093 & 4,060 & 867,132 & 9 & 1,074 & 219,194 & 2,654 & 219,194 \\
1 & 35 & 4,328 & 866,065 & 4,004 & 866,065 & 9 & 1,081 & 220,222 & 2,895 & 220,261 \\
2 & 35 & 4,327 & 871,085 & 4,083 & 871,124 & 9 & 1,082 & 215,202 & 2,796 & 215,202 \\
3 & 35 & 4,337 & 871,052 & 4,103 & 871,091 & 9 & 1,072 & 215,235 & 2,780 & 215,235 \\
4 & 36 & 4,309 & 869,853 & 4,201 & 869,892 & 8 & 1,100 & 216,434 & 2,526 & 216,434 \\
\bottomrule
\end{tabular}
\label{tab:fivefold}
\end{table}

\subsubsection{Dataset Usage}
We compared candidate detectors and classifiers on CODH using five-fold cross-validation with book-disjoint training and validation sets, as shown in Table~\ref{tab:fivefold}.
We evaluated reading-order prediction on the same validation pages, covering 5,409 pages and 1,086,287 annotated character bounding boxes across the five folds.
We also evaluated character patch extraction on CODH.

For each candidate classifier, we computed the mean top-1 accuracy across the five CODH validation folds at each training epoch.
We selected the epoch with the highest mean top-1 accuracy and evaluated the five fold-specific checkpoints from that epoch on the same 325,261 HI character patches.
Of these patches, 8,758 belonged to character classes absent from CODH.
HI therefore served as an out-of-domain (OOD) evaluation dataset for the CODH-trained classifiers.
After model selection, we trained the base classifier on the combined CODH and HI datasets.

All NDL pages used for pseudo-label generation and model adaptation came from the NDL training set.
We evaluated end-to-end Kuzushiji OCR on the NDL test set using NDLkotenOCR-Lite~\cite{toru2024development}, Honkoku-OCR~\cite{hashimoto2026honkoku}, GPT models~\cite{openaiModels}, and Qwen3.5-2B-Kuzushiji-OCR~\cite{cijs2026kuzushiji} as baselines.
However, we could not verify whether the training data of NDLkotenOCR-Lite, Honkoku-OCR, and Qwen3.5-2B-Kuzushiji-OCR overlapped with the NDL test set.

\subsection{Evaluation Metrics}
We report all task-specific performance metrics as percentages (\%) and inference latency in milliseconds (ms).
We measure model complexity in terms of the number of parameters (Params) and floating-point operations (FLOPs).

\subsubsection{Character Detection}
We evaluate detection using precision, recall, and average precision (AP)~\cite{lin2014microsoft}.
AP$_{50}$ uses an intersection-over-union (IoU) threshold of 0.50, and AP$_{50:95}$ averages AP over IoU thresholds from 0.50 to 0.95 in increments of 0.05.
We report parameters in millions, FLOPs in billions (GFLOPs), and latency per page.

\subsubsection{Character Classification}
We report top-1 and top-5 classification accuracies~\cite{russakovsky2015imagenet}, parameters in millions, FLOPs in millions (MFLOPs), and latency per character patch.

\subsubsection{Reading-Order Prediction}
We evaluate reading-order prediction using normalized edit similarity (NES)~\cite{dibia2023aligning}, contiguous query recall at lengths 5 and 10 (R@5 and R@10)~\cite{lamb2021predicting}, exact match rate (EMR), and reading-order character error rate ($\mathrm{CER}_{\mathrm{order}}$).
For each page, we constructed the reference reading order by sorting character instances by their numerical IDs in the CODH annotations.
Let $g$ and $p$ denote the reference and predicted sequences of character instance IDs, respectively.
All methods received the same randomly shuffled ground-truth character bounding boxes for each page.
Deep-AR additionally used visual features extracted from the page image.
We required $p$ to be a permutation of $g$, with each character instance appearing exactly once.

We compute NES for each page as follows:
\begin{equation*}
\operatorname{NES}(p,g) = 1-\frac{\operatorname{Lev}(p,g)}{\max(|p|,|g|)},
\end{equation*}
where $\operatorname{Lev}$ denotes the Levenshtein distance with unit costs for insertions, deletions, and substitutions, and $|p|$ and $|g|$ denote the lengths of the predicted and reference sequences, respectively.
If both sequences are empty, we set $\operatorname{NES}(p,g)=1$.
Within each fold, we compute the unweighted mean NES across pages.

R@$k$ measures the proportion of length-$k$ windows in $g$ that appear in $p$ with the same order and contiguity.
Following~\cite{lamb2021predicting} and the $n$-gram recall formulation of ROUGE-N~\cite{lin2004rouge}, we compute page-level R@$k$ for $|g|\geq k$ as follows:
\begin{equation*}
\mathrm{R}{@}k(p,g) = \frac{\sum_{i=1}^{|g|-k+1} \mathbb{I}\!\left[g_{i:i+k-1}\in W_k(p)\right]}{|g|-k+1},
\end{equation*}
where $W_k(p)$ denotes the set of contiguous length-$k$ windows in $p$, $g_{i:i+k-1}$ denotes the reference window starting at position $i$, and $\mathbb{I}[\cdot]$ is the indicator function.
Within each fold, we divide the total number of matched windows by the total number of reference windows across pages.
Pages with fewer than $k$ character instances contribute no windows.

EMR measures the proportion of pages for which the predicted sequence of character instance IDs exactly matches the reference sequence.
For a fold containing $N$ pages, we compute EMR as follows:
\begin{equation*}
\operatorname{EMR} = \frac{1}{N}\sum_{j=1}^{N}\mathbb{I}\!\left[p^{(j)}=g^{(j)}\right],
\end{equation*}
where $p^{(j)}$ and $g^{(j)}$ denote the predicted and reference ID sequences for page $j$, respectively.

$\mathrm{CER}_{\mathrm{order}}$ isolates the effect of reading-order prediction on transcription accuracy.
For each page, we concatenate the ground-truth character labels in the predicted and reference reading orders and remove whitespace to obtain $t_p$ and $t_g$, respectively.
We compute the micro-averaged $\mathrm{CER}_{\mathrm{order}}$ for each fold as follows:
\begin{equation*}
\mathrm{CER}_{\mathrm{order}} = \frac{\sum_{j=1}^{N}\operatorname{Lev}\!\left(t_p^{(j)},t_g^{(j)}\right)}{\sum_{j=1}^{N}|t_g^{(j)}|}.
\end{equation*}

NES, R@$k$, and EMR distinguish character instances by their unique IDs, whereas $\mathrm{CER}_{\mathrm{order}}$ operates on Unicode code points without normalization.
Swapping two instances of the same character therefore changes the ID sequence but leaves the transcription unchanged.
We also report inference latency per page with a batch size of~1.

\subsubsection{End-to-End OCR}
We evaluate page transcriptions using end-to-end CER ($\mathrm{CER}_{\mathrm{e2e}}$), character-level match error rate (cMER), normalized edit distance (NED), and longest common subsequence F1 score (LCS-F1)~\cite{lin2004rouge}.

For each metric, we compute the micro-average by separately summing the numerators and denominators across all test pages before taking their ratio.

Let $p^{(j)}$ and $g^{(j)}$ denote the predicted and reference transcriptions of page $j$, respectively, after whitespace removal.
We compare Unicode code points without normalization.
We compute the edit count for page $j$ as follows:
\begin{equation*}
E_j = \operatorname{Lev}(p^{(j)},g^{(j)}) = S_j+D_j+I_j,
\end{equation*}
where $S_j$, $D_j$, and $I_j$ denote the numbers of substitutions, deletions, and insertions, respectively, in a minimum-edit alignment between the reference and predicted transcriptions.

$\mathrm{CER}_{\mathrm{e2e}}$ measures the total number of character edits relative to the total number of reference characters.
For $N$ test pages, we compute $\mathrm{CER}_{\mathrm{e2e}}$ as follows:
\begin{equation*}
\mathrm{CER}_{\mathrm{e2e}} = \frac{\sum_{j=1}^{N}E_j} {\sum_{j=1}^{N}|g^{(j)}|}.
\end{equation*}
If the reference transcription is empty, each predicted character counts as an insertion.

For cMER, we normalize the total edit count by the total number of alignment positions, including both matches and edits, as follows:
\begin{equation*}
\mathrm{cMER} = \frac{\sum_{j=1}^{N}E_j} {\sum_{j=1}^{N}(H_j+E_j)},
\end{equation*}
where $H_j$ denotes the number of matches in the selected minimum-edit alignment for page $j$.
Since $H_j+S_j+D_j=|g^{(j)}|$, the denominator equals the total number of reference characters plus the total number of insertions.
Although all minimum-edit alignments for a given page have the same edit count, they may differ in the number of matches.
During backtracking, we resolve ties by prioritizing matches, followed by substitutions, deletions, and insertions.

For NED, we normalize the total edit count by the sum of the longer transcription lengths across test pages as follows:
\begin{equation*}
\mathrm{NED} = \frac{\sum_{j=1}^{N}E_j} {\sum_{j=1}^{N}\max\!\left(|p^{(j)}|,|g^{(j)}|\right)}.
\end{equation*}

Let $L_j$ denote the length of the longest common subsequence of $p^{(j)}$ and $g^{(j)}$.
Characters in this subsequence appear in the same order in both transcriptions but need not be contiguous.
We compute micro-averaged LCS-F1 as follows:
\begin{equation*}
\mathrm{LCS\text{-}F1} = \frac{2\sum_{j=1}^{N}L_j} {\sum_{j=1}^{N}\left(|p^{(j)}|+|g^{(j)}|\right)}.
\end{equation*}

\subsection{Methods Compared}
\subsubsection{Character Detection}
We compared YOLOv8-L~\cite{jocher2023yolov8}, YOLOv9-C~\cite{wang2024yolov9}, YOLOv10-L~\cite{wang2024yolov10}, YOLO11-L~\cite{jocher2024yolo11}, and YOLOv12-L~\cite{tian2026yolov12} using five-fold cross-validation on the CODH dataset.

\subsubsection{Character Classification}
We compared ResNet-18~\cite{he2016deep}, MobileNetV3-Large (MobileNetV3-L)~\cite{howard2019searching}, and EfficientNet-B0~\cite{tan2019efficientnet}.
For each architecture, we compared training with cross-entropy (CE) alone and training with CE combined with each of five KD objectives~\cite{hinton2015distilling,zhao2022decoupled,huang2022knowledge,sun2024logit,jeong2026streamlined}.
Metom~\cite{imajuku2024metom} served as both the teacher model and a standalone classification baseline.
We also compared our fine-tuned classifier with Soramaru~\cite{hashimoto2026soramaru} on the HI dataset.
The detailed results are presented in Appendix~\ref{apx:cls_comparison}.

\subsubsection{Character Patch Extraction}
We compared Pillow~\cite{murray2025pillow}, OpenCV~\cite{bradski2000opencv}, and RoIAlign~\cite{he2017mask} for extracting $64\times64$-pixel character patches from the same ground-truth character bounding boxes.
We evaluated each method in terms of patch extraction latency and ResNet-18 classification accuracy on the resulting patches.

\subsubsection{Reading-Order Prediction}
We compared the proposed algorithm with three training-free baselines, namely Simple-Rules~\cite{lamb2021predicting}, Adaptive-Rules~\cite{lamb2021predicting}, and AdaCC~\cite{ju2026multistage}.
We also included Deep-AR~\cite{lamb2021predicting} as a training-based baseline and trained it using the hyperparameters reported in the original study.

\subsubsection{End-to-End OCR}
We compared the proposed KU\textsuperscript{2}OCR system with two open-weight CPU-based Kuzushiji OCR systems, NDLkotenOCR-Lite~\cite{toru2024development} and Honkoku-OCR~\cite{hashimoto2026honkoku}, on the NDL test set.
All three systems were evaluated using the same CPU.
We also evaluated several VLMs, including GPT models~\cite{openaiModels} and Qwen3.5-2B-Kuzushiji-OCR~\cite{cijs2026kuzushiji}, for direct Kuzushiji OCR.
Appendix~\ref{apx:vlm} compares their performance with that of KU\textsuperscript{2}OCR.

\subsection{Hardware and Software}
We conducted the experiments on Ubuntu using Python and PyTorch.
We performed training and validation on a single NVIDIA RTX PRO 6000 GPU with 96~GB of memory.
We measured inference latency on either an NVIDIA RTX A5000 GPU with 24~GB of memory or an Intel Core i5-11600K CPU, as specified in the corresponding tables.

We used Ultralytics~\cite{jocher2023yolov8} for detection, TorchVision~\cite{torchvision2016} for classification, and torchdistill~\cite{matsubara2021torchdistill} and mdistiller~\cite{zhao2023dot} for distillation. 
For character patch extraction, we used OpenCV~\cite{bradski2000opencv} on the CPU and RoIAlign~\cite{he2017mask} on the GPU.

\subsection{Training Settings}
\subsubsection{Character Detection}
We trained each candidate detector from scratch for up to 1,000 epochs using $1280\times1280$-pixel inputs and a batch size of 16.
We used stochastic gradient descent (SGD) with an initial learning rate of 0.01, momentum of 0.937, and weight decay of $5\times10^{-4}$.
We applied early stopping with a patience of 100 epochs.
For each detector and CODH fold, we selected the checkpoint that maximized the weighted validation score $0.1\,\mathrm{AP}_{50}+0.9\,\mathrm{AP}_{50:95}$.

During training, validation followed the default settings~\cite{jocher2024yolo11} of up to 300 detections per image and a confidence threshold of 0.001.
For the post-training evaluation reported in Table~\ref{tab:det}, we empirically increased the maximum number of detections per image to 1,000 and the confidence threshold to 0.1.

\subsubsection{Character Classification}
We initialized each candidate classifier with weights pretrained on ImageNet~\cite{russakovsky2015imagenet} and trained it for 100 epochs using $64\times64$-pixel inputs and a batch size of 512.
We used AdamW~\cite{loshchilov2018decoupled} with an initial learning rate of $10^{-3}$, weight decay of $10^{-4}$, and a cosine annealing learning rate schedule.

During KD, the frozen Metom teacher~\cite{imajuku2024metom} received $128\times128$-pixel inputs.
We computed CE over all student output classes.
For samples whose labels belonged to $\mathcal{C}_T$, we computed the distillation loss over the 2,703 aligned teacher and student logits.
We set $\lambda_{\mathrm{KD}}=1$ and used temperature $T=4$ for all temperature-dependent terms.

For DKD~\cite{zhao2022decoupled}, we set $\alpha=1$ and $\beta=8$ and applied a linear warm-up over the first 20 epochs.
For DIST~\cite{huang2022knowledge}, we set $\beta=\gamma=1$.
For LSKD~\cite{sun2024logit}, we set $\epsilon=10^{-7}$ for numerical stability.
For SKD~\cite{jeong2026streamlined}, we set the Tikhonov regularization parameter $\lambda=0.1$ and assigned unit weights to the instance-wise and direction-wise losses.

\subsubsection{Base Model Training and NDL Fine-Tuning}
We trained the base YOLO11-L detector~\cite{jocher2024yolo11} on all 5,409 CODH pages for 177 epochs and the base ResNet-18 classifier~\cite{he2016deep} on character patches from both CODH and HI for 97 epochs.

We initialized both models with their respective base model weights before fine-tuning on NDL.
Consistent with base training and inference, we used input resolutions of $1280\times1280$ pixels for the detector and $64\times64$ pixels for the classifier.
We fine-tuned the detector for 200 epochs using the original detection loss and SGD with a batch size of 16, an initial learning rate of $10^{-3}$, momentum of 0.937, and weight decay of $5\times10^{-4}$.
We fine-tuned the classifier for 100 epochs using AdamW with a batch size of 256, an initial learning rate of $10^{-4}$, weight decay of $10^{-4}$, and a cosine annealing learning rate schedule.
We used CE alone for both pseudo-labeled and replayed samples during fine-tuning.

We used no held-out validation set for either model during NDL fine-tuning.
For the detector, we selected the checkpoint with the highest $\mathrm{AP}_{50:95}$ on a fixed subset of pseudo-labeled training crops without data augmentation.
For the classifier, we selected the checkpoint with the highest top-1 accuracy on the training set.

\begin{table}[t]
\centering
\caption{Comparison of character detection models on the CODH dataset~\cite{codh2019japanese} using five-fold cross-validation.
All models were evaluated at an input resolution of $1280\times1280$.
Latency is reported in milliseconds per page at batch size 1 on an NVIDIA RTX A5000 GPU.
Metrics are reported as the mean $\pm$ sample standard deviation across folds.
The best value in each column is \underline{underlined}.}
\setlength{\tabcolsep}{7.5pt}
\begin{tabular}{@{}lrrrrrrr@{}}
\toprule
\textbf{Model} & \textbf{Params} & \textbf{GFLOPs} & \textbf{Latency} & \textbf{Precision} & \textbf{Recall} & $\mathbf{AP}_{50}$ & $\mathbf{AP}_{50:95}$ \\
\midrule
YOLOv8-L~\cite{jocher2023yolov8} & 43.61 & 659.24 & $23.95\!\pm\!0.06$ & $98.26\!\pm\!0.43$ & $\underline{98.08\!\pm\!0.61}$ & $98.72\!\pm\!0.55$ & $88.02\!\pm\!1.59$ \\
YOLOv9-C~\cite{wang2024yolov9} & 25.32 & 409.26 & $22.28\!\pm\!0.12$ & $98.26\!\pm\!0.49$ & $98.02\!\pm\!0.61$ & $98.70\!\pm\!0.56$ & $87.96\!\pm\!1.53$ \\
YOLOv10-L~\cite{wang2024yolov10} & 25.72 & 505.24 & $25.69\!\pm\!0.08$ & $\underline{98.40\!\pm\!0.39}$ & $94.76\!\pm\!1.32$ & $97.08\!\pm\!0.49$ & $87.18\!\pm\!1.59$ \\
YOLO11-L~\cite{jocher2024yolo11} & \underline{25.28} & 346.28 & $\underline{21.10\!\pm\!0.11}$ & $98.28\!\pm\!0.43$ & $97.96\!\pm\!0.67$ & $\underline{98.74\!\pm\!0.48}$ & $88.26\!\pm\!1.43$ \\
YOLOv12-L~\cite{tian2026yolov12} & 26.39 & \underline{328.28} & $56.44\!\pm\!0.06$ & $98.16\!\pm\!0.46$ & $97.98\!\pm\!0.71$ & $98.70\!\pm\!0.60$ & $\underline{88.34\!\pm\!1.45}$ \\
\bottomrule
\end{tabular}
\label{tab:det}
\end{table}

\subsubsection{Region Score Network}
We initialized the ResNet-50 encoder~\cite{he2016deep} with weights pretrained on ImageNet~\cite{russakovsky2015imagenet}.
From the 5,409 retained CODH pages, we extracted 41,383 training tiles of $1280\times1280$ pixels with a 256-pixel overlap, adding tiles as needed to ensure coverage of all annotated characters.
We generated Gaussian target heatmaps with $\sigma=0.25$ in normalized bounding-box coordinates.

For OHEM~\cite{shrivastava2016training}, we treated pixels with target scores of at least 0.1 as positive.
We selected up to three hard negative pixels per positive pixel and up to 500 hard negative pixels for samples without positive pixels.
We trained the RSN on CODH for 50,000 steps using Adam with a batch size of 32 and an initial learning rate of $2\times10^{-4}$, which we halved every 10,000 steps.
For domain adaptation, we resized each text-line crop from the NDL training set so that its shorter side measured 96 pixels and extracted tiles of up to $1280\times1280$ pixels with a 128-pixel overlap.
We fine-tuned the RSN for 20,000 steps with a batch size of 16 and an initial learning rate of $2\times10^{-5}$, halved every 5,000 steps.
We used a weight decay of $5\times10^{-4}$ in both training stages and froze the running statistics of the batch normalization layers during fine-tuning.
For pseudo-label generation, we applied Gaussian smoothing with $\sigma=0.6$ before watershed segmentation.
We selected local maxima with a prominence of at least 0.02 as candidate watershed markers and set the relative boundary threshold to $\rho=e^{-2}$.

\subsubsection{Quality Filtering}
We limited the pairwise IoU between candidate character bounding boxes to 0.55.
We rejected a text line if the peak region score of any character was below 0.2 or if the mean peak score across all characters in the line was below 0.4.
We required the normalized distance between consecutive character centers to lie within $[0.35, 3.0]$.
We set the maximum normalized cross-axis residual to 0.45 and the ink overflow ratio threshold to 0.08.

\subsection{Inference Settings}
For end-to-end inference, we used $1280\times1280$-pixel inputs for the detector with a batch size of 1.
We set the detection confidence threshold to 0.1, the IoU threshold for non-maximum suppression (NMS) to 0.6, and the maximum number of detections per page to 3,000.
We padded each character patch with white pixels, resized it to $64\times64$ pixels, and normalized it using the ImageNet~\cite{russakovsky2015imagenet} mean and standard deviation.
We performed character classification with a batch size of 512 and an empirically set confidence threshold of 0.5.
For reading-order prediction, we set the text block segmentation coefficients to $\alpha=1.5$ and $\beta=3.0$ and the column clustering coefficient to $\gamma=0.8$.

\subsection{Base Model Results}
\subsubsection{Detection Results}
Table~\ref{tab:det} compares five YOLO detectors on the CODH dataset.
YOLOv12-L achieved the highest mean $\mathrm{AP}_{50:95}$ of 88.34\%, followed by YOLO11-L at 88.26\%.
YOLO11-L had the lowest mean latency at 21.10 ms per page, compared with 56.44 ms for YOLOv12-L, the fewest parameters of 25.28 million, and the highest mean $\mathrm{AP}_{50}$ of 98.74\%.
We selected YOLO11-L for its lower latency and the small difference in the mean $\mathrm{AP}_{50:95}$ between the two models.

\begin{figure}[t]
\centering
\includegraphics[width=\linewidth]{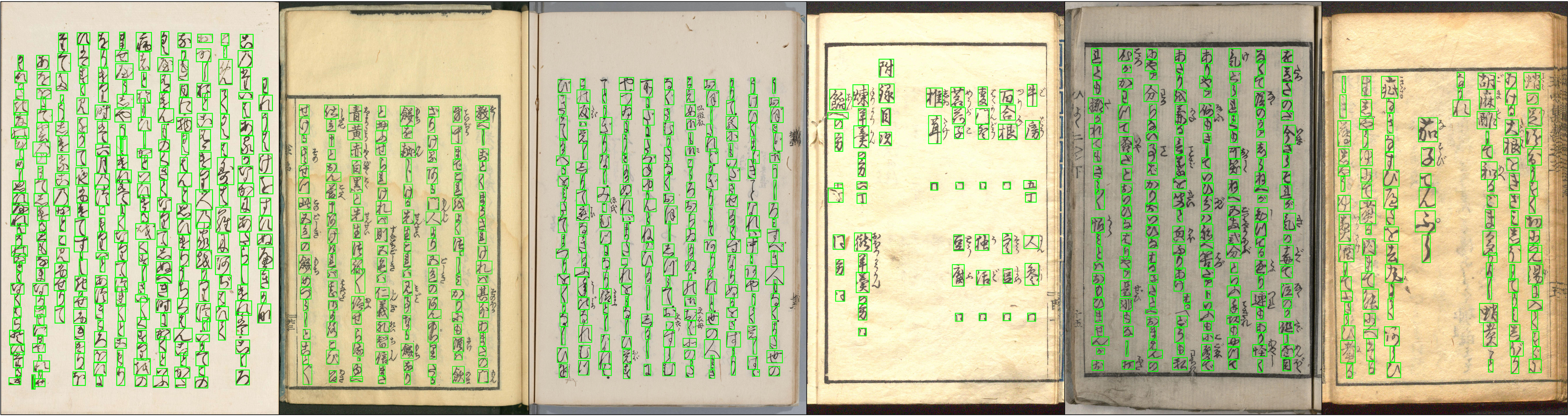}
\caption{Examples of character detection results from YOLO11-L~\cite{jocher2024yolo11} trained on all 5,409 pages of the CODH dataset for 177 epochs.}
\label{fig:det}
\end{figure}

To select the number of epochs for training YOLO11-L on all 5,409 CODH pages, we computed the unweighted mean of the validation $\mathrm{AP}_{50:95}$ for each epoch completed in all five YOLO11-L runs.
Appendix~\ref{apx:det} shows the training curves. 
The mean validation $\mathrm{AP}_{50:95}$ peaked at epoch 177, so we trained the base detector for 177 epochs on all 5,409 retained CODH pages. 
Fig.~\ref{fig:det} shows example character detections from the trained detector.

\begin{table}[t]
\centering
\caption{Comparison of character classifiers trained with cross-entropy (CE) loss alone on the CODH~\cite{codh2019japanese} dataset under book-level five-fold cross-validation.
Top-1 and top-5 accuracies (\%) are reported as the mean $\pm$ sample standard deviation across folds.}
\setlength{\tabcolsep}{9.8pt}
\begin{tabular}{@{}lrrrrrr@{}}
\toprule
\multirow{2}{*}{\textbf{Model}} & \multirow{2}{*}{\textbf{Params}} & \multirow{2}{*}{\textbf{MFLOPs}} & \multicolumn{2}{c}{\textbf{Training Set}} & \multicolumn{2}{c}{\textbf{Validation Set}} \\
\cmidrule(lr){4-5} \cmidrule(l){6-7}
& & & \textbf{Top-1 Acc.} & \textbf{Top-5 Acc.} & \textbf{Top-1 Acc.} & \textbf{Top-5 Acc.} \\
\midrule
ResNet-18~\cite{he2016deep} & 13.40 & 300.52 & $100.00\!\pm\!0.01$ & $100.00\!\pm\!0.00$ & $92.74\!\pm\!1.09$ & $97.78\!\pm\!0.51$ \\
MobileNetV3-L~\cite{howard2019searching} & 9.75 & 51.26 & $99.99\!\pm\!0.00$ & $100.00\!\pm\!0.00$ & $92.22\!\pm\!1.16$ & $97.63\!\pm\!0.49$ \\
EfficientNet-B0~\cite{tan2019efficientnet} & 9.55 & 75.01 & $99.97\!\pm\!0.01$ & $100.00\!\pm\!0.00$ & $92.65\!\pm\!1.19$ & $97.78\!\pm\!0.51$ \\
\bottomrule
\end{tabular}
\label{tab:cls}
\end{table}

\begin{table}[t]
\centering
\caption{Comparison of character classification on the OOD evaluation set from the HI dataset~\cite{hi2023kuzushiji}.
The teacher Metom has 2,703 output classes and uses $128\times128$ inputs. 
The CODH-trained students have 4,328 output classes and use $64\times64$ inputs.
A dash in a student row denotes training without distillation.
Parameter counts are in millions, computational cost is in MFLOPs, and latency is in milliseconds per character patch on an NVIDIA RTX A5000 GPU.
Student accuracies (\%) are reported as the mean $\pm$ sample standard deviation of the five fold-specific models evaluated on the same HI character patches.
We evaluated Metom's accuracy once and report its latency as the mean $\pm$ sample standard deviation over five runs.
The best values within each student are \underline{underlined}.}
\setlength{\tabcolsep}{10.4pt}
\begin{tabular}{@{}llrrrrr@{}}
\toprule
\textbf{Model} & \textbf{Distillation} & \textbf{Params} & \textbf{MFLOPs} & \textbf{Latency} & \textbf{Top-1 Acc.} & \textbf{Top-5 Acc.} \\
\midrule
Metom~\cite{imajuku2024metom} & -- & 5.64 & 665.93 & $1.77\!\pm\!0.04$ & $42.77$ & $62.95$ \\
\midrule
\multirow{6}{*}{ResNet-18~\cite{he2016deep}} & -- & \multirow{6}{*}{13.40} & \multirow{6}{*}{300.52} & $\underline{1.35\!\pm\!0.02}$ & $42.27\!\pm\!0.42$ & $60.76\!\pm\!0.28$ \\
 & KD~\cite{hinton2015distilling} & & & $\underline{1.35\!\pm\!0.01}$ & $\underline{47.14\!\pm\!0.42}$ & $\underline{67.23\!\pm\!0.22}$ \\
 & DKD~\cite{zhao2022decoupled} & & & $\underline{1.35\!\pm\!0.01}$ & $46.13\!\pm\!0.23$ & $66.70\!\pm\!0.19$ \\
 & DIST~\cite{huang2022knowledge} & & & $\underline{1.35\!\pm\!0.02}$ & $45.17\!\pm\!0.26$ & $65.71\!\pm\!0.21$ \\
 & LSKD~\cite{sun2024logit} & & & $1.37\!\pm\!0.02$ & $45.01\!\pm\!0.28$ & $65.23\!\pm\!0.28$ \\
 & SKD~\cite{jeong2026streamlined} & & & $\underline{1.35\!\pm\!0.02}$ & $47.02\!\pm\!0.42$ & $66.88\!\pm\!0.32$ \\
\midrule
\multirow{6}{*}{MobileNetV3-L~\cite{howard2019searching}} & -- & \multirow{6}{*}{9.75} & \multirow{6}{*}{51.26} & $2.46\!\pm\!0.04$ & $41.00\!\pm\!0.43$ & $58.99\!\pm\!0.59$ \\
 & KD~\cite{hinton2015distilling} & & & $2.48\!\pm\!0.05$ & $\underline{46.77\!\pm\!0.50}$ & $\underline{67.29\!\pm\!0.40}$ \\
 & DKD~\cite{zhao2022decoupled} & & & $2.49\!\pm\!0.08$ & $45.71\!\pm\!0.24$ & $66.66\!\pm\!0.29$ \\
 & DIST~\cite{huang2022knowledge} & & & $2.47\!\pm\!0.05$ & $44.63\!\pm\!0.11$ & $65.35\!\pm\!0.17$ \\
 & LSKD~\cite{sun2024logit} & & & $\underline{2.43\!\pm\!0.03}$ & $44.73\!\pm\!0.47$ & $65.18\!\pm\!0.50$ \\
 & SKD~\cite{jeong2026streamlined} & & & $2.45\!\pm\!0.04$ & $46.58\!\pm\!0.37$ & $67.24\!\pm\!0.28$ \\
\midrule
\multirow{6}{*}{EfficientNet-B0~\cite{tan2019efficientnet}} & -- & \multirow{6}{*}{9.55} & \multirow{6}{*}{75.01} & $2.94\!\pm\!0.04$ & $42.48\!\pm\!0.67$ & $61.15\!\pm\!0.78$ \\
 & KD~\cite{hinton2015distilling} & & & $2.96\!\pm\!0.05$ & $\underline{47.52\!\pm\!0.29}$ & $\underline{67.97\!\pm\!0.44}$ \\
 & DKD~\cite{zhao2022decoupled} & & & $\underline{2.92\!\pm\!0.01}$ & $46.00\!\pm\!0.38$ & $66.98\!\pm\!0.32$ \\
 & DIST~\cite{huang2022knowledge} & & & $2.98\!\pm\!0.07$ & $44.83\!\pm\!0.34$ & $65.61\!\pm\!0.31$ \\
 & LSKD~\cite{sun2024logit} & & & $2.98\!\pm\!0.08$ & $45.50\!\pm\!0.27$ & $66.24\!\pm\!0.33$ \\
 & SKD~\cite{jeong2026streamlined} & & & $2.98\!\pm\!0.05$ & $47.31\!\pm\!0.56$ & $67.73\!\pm\!0.56$ \\
\bottomrule
\end{tabular}
\label{tab:cls_ood}
\end{table}

\subsubsection{Classification Results}
Table~\ref{tab:cls} compares the three classifiers across the five validation folds on the CODH dataset.
ResNet-18 achieved the highest mean top-1 accuracy of 92.74\% and tied with EfficientNet-B0 for the highest mean top-5 accuracy of 97.78\%.
MobileNetV3-L required the fewest FLOPs at 51.26 million, while EfficientNet-B0 had the fewest parameters at 9.55 million.

Table~\ref{tab:cls_ood} presents the OOD evaluation results of the CODH-trained student models on HI.
For each model, we counted samples whose ground-truth labels fell outside its output class set as incorrect when computing both top-1 and top-5 accuracies.
Without distillation, ResNet-18, MobileNetV3-L, and EfficientNet-B0 achieved mean top-1 accuracies of 42.27\%, 41.00\%, and 42.48\%, respectively.

All five distillation methods improved both mean top-1 and top-5 accuracies over their respective CE baselines.
Conventional KD~\cite{hinton2015distilling} yielded the highest mean top-1 and top-5 accuracies for all three student architectures.
For ResNet-18, conventional KD increased mean top-1 accuracy from 42.27\% to 47.14\% and mean top-5 accuracy from 60.76\% to 67.23\%, corresponding to gains of 4.87 and 6.47 percentage points, respectively.
Metom achieved top-1 and top-5 accuracies of 42.77\% and 62.95\%, respectively, with fewer output classes than the student models on the same HI character patches.
EfficientNet-B0 with conventional KD achieved the highest mean top-1 accuracy of 47.52\% on HI.
ResNet-18 with conventional KD achieved a mean top-1 accuracy only 0.38 percentage points lower while reducing inference latency per character patch by 54.39\%, from 2.96~ms to 1.35~ms.
We therefore selected ResNet-18 with conventional KD as the base classifier.

As shown in Appendix~\ref{apx:cls}, the mean validation top-1 accuracy across the five CODH folds peaked at epoch 97.
We therefore trained the base classifier for 97 epochs on 1,411,587 character patches from CODH and HI, keeping the Metom teacher frozen.
Of the 6,781 output classes, 2,703 were shared with Metom and received both CE and KD supervision, while the remaining 4,078 received CE supervision alone.
In addition, Appendix~\ref{apx:cls_comparison} provides a comparison between the fine-tuned KU\textsuperscript{2}OCR classifier and Soramaru~\cite{hashimoto2026soramaru} on the HI dataset.

\begin{table}[t]
\centering
\caption{Comparison of character patch extraction methods on all 1,086,287 CODH character instances.
Latency was measured on an Intel Core i5-11600K CPU or an NVIDIA RTX A5000 GPU, excluding image loading, decoding, and classifier inference.
Total latency was measured independently and includes additional processing overhead.
The evaluation metrics are reported as the mean $\pm$ sample standard deviation across the five validation folds.}
\setlength{\tabcolsep}{26.6pt}
\begin{tabular}{@{}lrrr@{}}
\toprule
\textbf{Item} & \textbf{Pillow~\cite{murray2025pillow}} & \textbf{OpenCV~\cite{bradski2000opencv}} & \textbf{RoIAlign~\cite{he2017mask}} \\
\midrule
Execution device & CPU & CPU & GPU \\
\midrule
\multicolumn{4}{@{}l}{\textbf{Latency Breakdown (ms/page)} $\downarrow$} \\
Input preparation & $0.00\!\pm\!0.00$ & $4.48\!\pm\!0.75$ & $10.19\!\pm\!1.64$ \\
Patch extraction and resizing & $16.49\!\pm\!1.95$ & $3.72\!\pm\!0.23$ & $2.15\!\pm\!0.15$ \\
Patch normalization and transfer & $5.58\!\pm\!0.10$ & $3.81\!\pm\!0.11$ & $0.079\!\pm\!0.001$ \\
Total latency & $22.34\!\pm\!2.00$ & $12.05\!\pm\!0.99$ & $12.44\!\pm\!1.78$ \\
\midrule
\multicolumn{4}{@{}l}{\textbf{Character Classification Accuracy (\%)} $\uparrow$} \\
Top-1 Accuracy & $95.68\!\pm\!0.73$ & $95.64\!\pm\!0.72$ & $95.69\!\pm\!0.72$ \\
Top-5 Accuracy & $99.42\!\pm\!0.13$ & $99.41\!\pm\!0.13$ & $99.42\!\pm\!0.13$ \\
\bottomrule
\end{tabular}
\label{tab:crop}
\end{table}

\subsubsection{Character Patch Extraction Results}
Table~\ref{tab:crop} compares three character patch extraction methods using the same ground-truth character bounding boxes.
Each method produced $64\times64$-pixel character patches for evaluation with ResNet-18 classifiers trained using KD~\cite{hinton2015distilling}.
OpenCV achieved the lowest mean total latency of 12.05~ms per page, representing a 46.06\% reduction compared with Pillow's 22.34~ms per page.
RoIAlign achieved the lowest extraction and resizing latency of 2.15~ms per page.
However, input preparation alone required 10.19~ms per page, and the measured total latency was 12.44~ms per page on the GPU.
Classification accuracy varied little across the three methods, with mean top-1 accuracy ranging from 95.64\% to 95.69\% and mean top-5 accuracy ranging from 99.41\% to 99.42\%.
We therefore selected OpenCV for CPU-based patch extraction and RoIAlign for GPU-based patch extraction.

\subsubsection{Reading-Order Prediction Results}
Table~\ref{tab:order} compares the reading-order prediction methods using the same ground-truth character bounding boxes.
Our method achieved the highest mean NES, R@5, R@10, and EMR of 97.36\%, 97.31\%, 95.79\%, and 77.39\%, respectively, and the lowest mean $\mathrm{CER}_{\mathrm{order}}$ of 1.93\%.
Compared with AdaCC~\cite{ju2026multistage}, our method improved NES and EMR by 1.32 and 2.95 percentage points, respectively, and reduced $\mathrm{CER}_{\mathrm{order}}$ from 3.06\% to 1.93\%, a relative reduction of 36.93\%.
Our method required 5.29~ms per page on the CPU, compared with 1.84~ms for AdaCC on the same CPU.
Deep-AR~\cite{lamb2021predicting} required 530.16~ms per page on the GPU.
Appendix~\ref{apx:order} presents examples of predicted reading orders for the different methods alongside the corresponding reference reading orders.

\begin{table}[t]
\centering
\caption{Comparison of reading-order prediction on the CODH~\cite{codh2019japanese} dataset under book-level five-fold cross-validation. 
All methods received the same ground-truth character bounding boxes.
Latency includes preprocessing, inference, and postprocessing at batch size 1.
We evaluated Deep-AR~\cite{lamb2021predicting} on an NVIDIA RTX A5000 GPU and all other methods on an Intel Core i5-11600K CPU.
The evaluation metrics are reported as the mean $\pm$ sample standard deviation across folds.
The best value in each metric column is \underline{underlined}.}
\setlength{\tabcolsep}{8.4pt}
\begin{tabular}{@{}lrrrrrr@{}}
\toprule
\textbf{Method} & \textbf{Latency} & \textbf{NES} & \textbf{R@5} & \textbf{R@10} & \textbf{EMR} & $\mathbf{CER}_{\mathbf{order}}$ \\
\midrule
\multicolumn{7}{@{}l}{\textbf{Training-based (GPU)}} \\
Deep-AR~\cite{lamb2021predicting} & $530.16\!\pm\!25.24$ & $94.22\!\pm\!2.91$ & $94.41\!\pm\!2.70$ & $91.63\!\pm\!3.83$ & $66.61\!\pm\!10.42$ & $4.08\!\pm\!2.22$ \\
\midrule
\multicolumn{7}{@{}l}{\textbf{Training-free (CPU)}} \\
Simple-Rules~\cite{lamb2021predicting} & $89.09\!\pm\!3.23$ & $89.12\!\pm\!3.59$ & $88.62\!\pm\!3.08$ & $79.62\!\pm\!4.56$ & $37.23\!\pm\!10.79$ & $10.11\!\pm\!3.04$ \\
Adaptive-Rules~\cite{lamb2021predicting} & $127.31\!\pm\!4.38$ & $89.81\!\pm\!2.96$ & $87.41\!\pm\!2.36$ & $78.04\!\pm\!3.52$ & $25.21\!\pm\!6.88$ & $9.34\!\pm\!2.55$ \\
AdaCC~\cite{ju2026multistage} & $\underline{1.84\!\pm\!0.03}$ & $96.04\!\pm\!3.74$ & $95.72\!\pm\!4.06$ & $93.81\!\pm\!5.66$ & $74.44\!\pm\!11.69$ & $3.06\!\pm\!3.21$ \\
Ours & $5.29\!\pm\!0.21$ & $\underline{97.36\!\pm\!2.43}$ & $\underline{97.31\!\pm\!2.40}$ & $\underline{95.79\!\pm\!3.42}$ & $\underline{77.39\!\pm\!9.63}$ & $\underline{1.93\!\pm\!2.12}$ \\
\bottomrule
\end{tabular}
\label{tab:order}
\end{table}

\subsection{End-to-End OCR Results}
Table~\ref{tab:ocr} compares KU\textsuperscript{2}OCR with NDLkotenOCR-Lite~\cite{toru2024development} and Honkoku-OCR~\cite{hashimoto2026honkoku} on the NDL test set.
The base KU\textsuperscript{2}OCR system employed a detector trained on CODH and a classifier trained on both CODH and HI.
It achieved a $\mathrm{CER}_{\mathrm{e2e}}$ of 52.30\% and a mean CPU latency of 750.34~ms per page.
The corresponding values were 62.61\% and 971.52~ms per page for NDLkotenOCR-Lite and 52.37\% and 42,947.06~ms per page for Honkoku-OCR.

We fine-tuned both the detector and the classifier using pseudo-labels generated from the NDL training set, with a source-domain replay ratio of 0.25 for each model.
Of the 6,781 output classes of the base classifier, 6,753 belonged to the Unicode general categories \texttt{Lo}, \texttt{Lm}, or \texttt{Nl}.
Fine-tuning increased the number of output classes belonging to these categories to 7,004.
After whitespace removal, the NDL test transcriptions contained 3,983 distinct character classes, of which 3,940 belonged to these three categories.
We define class coverage as the percentage of these 3,940 character classes supported by each OCR system.
Fine-tuning increased class coverage from 95.30\% to 97.77\%, a gain of 2.47 percentage points.
The resulting coverage exceeded the 97.23\% achieved by NDLkotenOCR-Lite but remained below the 99.52\% achieved by Honkoku-OCR, which supported the largest number of character classes, totaling 7,387.

Fine-tuning reduced $\mathrm{CER}_{\mathrm{e2e}}$ from 52.30\% to 46.69\%, corresponding to a relative reduction of 10.73\%.
It also reduced cMER from 47.37\% to 42.72\% and NED from 48.73\% to 43.93\%, while increasing LCS-F1 from 64.54\% to 68.53\%.
These results indicate that fine-tuning improved transcription accuracy across all four evaluation metrics.

Among the three systems, fine-tuned KU\textsuperscript{2}OCR achieved the lowest $\mathrm{CER}_{\mathrm{e2e}}$ and mean CPU latency.
Compared with NDLkotenOCR-Lite and Honkoku-OCR, it reduced $\mathrm{CER}_{\mathrm{e2e}}$ by 25.43\% and 10.85\%, respectively, and mean CPU latency by 25.68\% and 98.32\%, respectively.
However, Honkoku-OCR achieved the lowest cMER and NED of 40.15\% and 41.21\%, respectively, and the highest LCS-F1 of 71.10\%.
$\mathrm{CER}_{\mathrm{e2e}}$ normalizes the edit count by the length of the reference transcription, whereas cMER normalizes it by the total number of alignment positions, including insertions.
Consequently, differences in insertion counts can lead to different system rankings under these two metrics.

\begin{figure}[t]
\centering
\includegraphics[width=\linewidth]{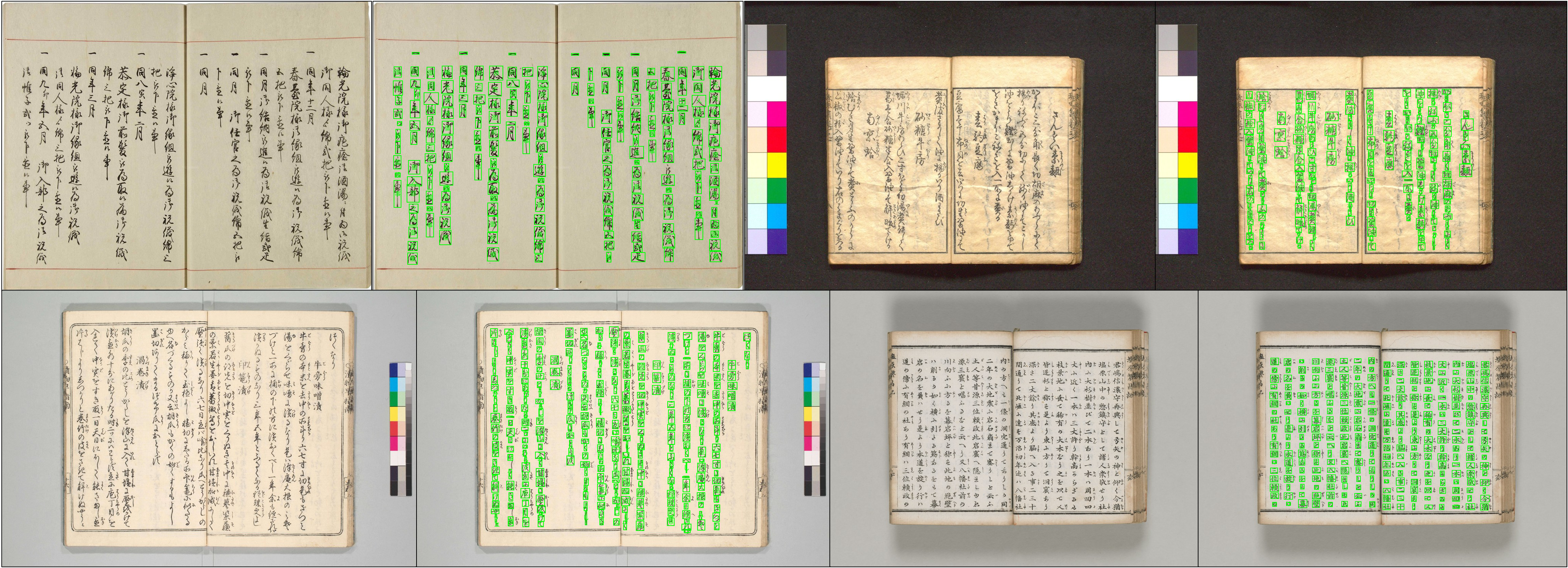}
\caption{Examples of page-level transcriptions produced by the fine-tuned KU\textsuperscript{2}OCR system for pages from four different books. 
Each pair shows the original page image on the left and a visualization of the corresponding transcription on the right.}
\label{fig:ocr}
\end{figure}

Fig.~\ref{fig:ocr} presents example transcriptions generated by fine-tuned KU\textsuperscript{2}OCR for pages from four different books.
Appendix~\ref{apx:vlm} compares the end-to-end Kuzushiji OCR performance of KU\textsuperscript{2}OCR with that of the evaluated VLMs.

\begin{table}[t]
\centering
\caption{Comparison of end-to-end OCR results on the NDL test set~\cite{ndl2024minhon}.
Latency was measured in milliseconds per page on an Intel Core i5-11600K CPU and reported as the mean $\pm$ sample standard deviation over five runs.
The \emph{Classes} column counts distinct recognition classes whose labels belong to the Unicode general categories \texttt{Lo}, \texttt{Lm}, or \texttt{Nl}.
\emph{Coverage} (\%) denotes the percentage of the 3,940 distinct test-set character classes in these categories supported by each system.
The best value in each column is \underline{underlined}.}
\setlength{\tabcolsep}{8pt}
\begin{tabular}{@{}lrrrrrrr@{}}
\toprule
\textbf{System} & \textbf{Classes} & \textbf{Coverage} & \textbf{Latency} & $\mathbf{CER}_{\mathbf{e2e}}$ & \textbf{cMER} & \textbf{NED} & \textbf{LCS-F1} \\
\midrule
NDLkotenOCR-Lite~\cite{toru2024development} & 6,796 & 97.23 & $971.52\!\pm\!10.23$ & 62.61 & 42.46 & 43.34 & 70.84 \\
Honkoku-OCR~\cite{hashimoto2026honkoku} & \underline{7,387} & \underline{99.52} & $42{,}947.06\!\pm\!153.99$ & 52.37 & \underline{40.15} & \underline{41.21} & \underline{71.10} \\
KU\textsuperscript{2}OCR (Base) & 6,753 & 95.30 & $750.34\!\pm\!2.84$ & 52.30 & 47.37 & 48.73 & 64.54 \\
KU\textsuperscript{2}OCR (Fine-tuned) & 7,004 & 97.77 & $\underline{722.08\!\pm\!2.33}$ & \underline{46.69} & 42.72 & 43.93 & 68.53 \\
\bottomrule
\end{tabular}
\label{tab:ocr}
\end{table}

\subsection{Character-Level Pseudo-Label Generation}
\subsubsection{Region Score Network Training and Fine-Tuning}
We applied the CODH-trained RSN to 323,714 text-line crops with valid reference character counts from the NDL training set~\cite{ndl2024minhon} and extracted candidate character bounding boxes from the predicted region score maps using watershed segmentation~\cite{vincent1991watersheds}.
Of these text lines, 67,586 had matching predicted and reference character counts.
For these lines, we aligned the candidate boxes with the transcribed characters in reading order and applied quality filtering.
This initial pass yielded 331,968 pseudo-labeled character boxes from 48,379 text lines.
We then fine-tuned the RSN from its CODH-trained weights for 20,000 steps using these pseudo-labels with a CODH replay ratio of 0.25.
Table~\ref{tab:pseudo_retention} compares text-line retention before and after RSN fine-tuning at four count matching (CM) thresholds.
We evaluated both models on the same 323,714 NDL training lines using identical threshold-based decoding settings.
Fine-tuning increased retention at all four thresholds.
The number of lines with exact count matches increased from 67,586 to 105,397, a relative increase of 55.95\%.
The corresponding match rate rose from 20.88\% to 32.56\%, an increase of 11.68 percentage points.
The largest absolute increase occurred at $\mathrm{CM}\geq80\%$, where the retention rate rose from 42.88\% to 60.53\%, yielding an additional 57,139 lines.

\begin{table}[t]
\centering
\caption{Text-line retention at different count matching (CM) thresholds before and after RSN fine-tuning.
The RSN was fine-tuned using NDL pseudo-labels and CODH replay.
Retention rates are calculated over the same 323,714 NDL training lines.
Absolute and relative increases are computed with respect to the initial model at each threshold.}
\label{tab:pseudo_retention}
\setlength{\tabcolsep}{21.4pt}
\begin{tabular}{@{}lrrrr@{}}
\toprule
\textbf{\begin{tabular}[c]{@{}l@{}}CM\\Threshold\end{tabular}}
&
\textbf{\begin{tabular}[c]{@{}r@{}}Initial Model\\Count (\% of Total)\end{tabular}}
&
\textbf{\begin{tabular}[c]{@{}r@{}}Fine-Tuned Model\\Count (\% of Total)\end{tabular}}
&
\textbf{\begin{tabular}[c]{@{}r@{}}Absolute\\Increase\end{tabular}}
&
\textbf{\begin{tabular}[c]{@{}r@{}}Relative\\Increase\end{tabular}}
\\
\midrule
$100\%$     & 67,586 (20.88\%)  & 105,397 (32.56\%) & +37,811 & +55.95\% \\
$\geq 90\%$ & 96,978 (29.96\%)  & 147,752 (45.64\%) & +50,774 & +52.36\% \\
$\geq 80\%$ & 138,819 (42.88\%) & 195,958 (60.53\%) & +57,139 & +41.16\% \\
$\geq 70\%$ & 167,569 (51.76\%) & 222,867 (68.85\%) & +55,298 & +33.00\% \\
\bottomrule
\end{tabular}
\end{table}

\begin{table}[t]
\centering
\caption{Number of training samples per epoch at different replay ratios.
\emph{NDL} and \emph{Replay} samples comprise page crops and CODH pages for detection, respectively, and character patches from NDL and CODH/HI for classification, respectively.}
\setlength{\tabcolsep}{18pt}
\begin{tabular}{@{}lrrrrrr@{}}
\toprule
\multirow{2}{*}{\textbf{Replay Ratio}} & \multicolumn{3}{c}{\textbf{Character Detection}} & \multicolumn{3}{c}{\textbf{Character Classification}} \\
\cmidrule(lr){2-4} \cmidrule(l){5-7}
& \textbf{NDL} & \textbf{Replay} & \textbf{Total} & \textbf{NDL} & \textbf{Replay} & \textbf{Total} \\
\midrule
0.00 & 1,244 & 0 & 1,244 & 542,905 & 0 & 542,905 \\
0.25 & 1,244 & 415 & 1,659 & 542,905 & 180,968 & 723,873 \\
0.50 & 1,244 & 1,244 & 2,488 & 542,905 & 542,905 & 1,085,810 \\
0.75 & 1,244 & 3,732 & 4,976 & 542,905 & 1,628,715 & 2,171,620 \\
\bottomrule
\end{tabular}
\label{tab:replay_samples}
\end{table}

\subsubsection{Fine-Tuning Data for Character Detection and Classification}
We applied quality filtering to the 105,397 text lines with exact count matches obtained using the fine-tuned RSN on the NDL training set~\cite{ndl2024minhon}.
Of these, 73,993 text lines passed quality filtering, yielding 542,905 pseudo-labeled character patches for classifier fine-tuning.

For detector fine-tuning, we used a sliding window to extract $640\times640$-pixel crops from the original page images without scaling or padding.
We retained only crops for which all intersecting annotated text lines passed quality filtering and no character bounding boxes were truncated by the crop boundary, yielding 1,244 training samples.
During detector fine-tuning, each $640\times640$-pixel crop was upscaled to the $1280\times1280$ input resolution using bilinear interpolation, while replayed CODH pages were resized and padded to the same resolution.

Table~\ref{tab:replay_samples} reports the number of training samples per epoch at different replay ratios.
We kept the number of NDL samples fixed and added CODH~\cite{codh2019japanese} pages for detection and character patches from CODH and HI~\cite{hi2023kuzushiji} for classification.
At a replay ratio of 0.75, each epoch comprised 4,976 detection samples or 2,171,620 classification samples, four times the corresponding numbers without replay.
Consequently, higher replay ratios increased the total number of training samples processed over the same number of epochs.

\begin{table}[t]
\centering
\caption{End-to-end OCR results (\%) on the NDL test set after fine-tuning the detector (Det.), the classifier (Cls.), or both.
The replay ratio is the target fraction of source-domain samples drawn per epoch.
A dash (--) denotes a component that retained its base weights. 
A ratio of 0.00 denotes fine-tuning on the NDL training set alone.
The best value in each metric column is \underline{underlined}.}
\setlength{\tabcolsep}{22.8pt}
\begin{tabular}{@{}llrrrr@{}}
\toprule
\textbf{Replay (Det.)} & \textbf{Replay (Cls.)} & $\mathbf{CER}_{\mathbf{e2e}}$ & \textbf{cMER} & \textbf{NED} & \textbf{LCS-F1} \\
\midrule
-- & -- & 52.30 & 47.37 & 48.73 & 64.54 \\
\midrule
0.00 & -- & 71.62 & 70.71 & 70.97 & 43.61 \\
0.25 & -- & 53.69 & 50.45 & 51.43 & 62.47 \\
0.50 & -- & 54.52 & 51.46 & 52.42 & 61.68 \\
0.75 & -- & 54.86 & 51.93 & 52.85 & 61.28 \\
\midrule
-- & 0.00 & 48.15 & 40.96 & 42.53 & 69.61 \\
-- & 0.25 & 47.80 & \underline{40.54} & \underline{42.09} & \underline{69.97} \\
-- & 0.50 & 47.99 & 40.60 & 42.12 & 69.84 \\
-- & 0.75 & 48.28 & 40.71 & 42.23 & 69.67 \\
\midrule
0.25 & 0.25 & \underline{46.69} & 42.72 & 43.93 & 68.53 \\
\bottomrule
\end{tabular}
\label{tab:replay_ablation}
\end{table}

\begin{table}[t]
\centering
\caption{Comparison of end-to-end OCR results on the NDL test set with and without additional quality filtering of pseudo-labels.
$\#\mathrm{Image}_{\mathrm{det}}$ and $\#\mathrm{Image}_{\mathrm{cls}}$ denote the numbers of pseudo-labeled page crops used to train the detector and pseudo-labeled character patches used to train the classifier, respectively.
Both configurations required an exact match between the predicted and reference character counts and used a replay ratio of 0.25 when fine-tuning the detector and classifier.}
\setlength{\tabcolsep}{16.2pt}
\begin{tabular}{@{}lllrrrr@{}}
\toprule
\textbf{Quality Filtering} & \#$\mathbf{Image}_{\mathbf{det}}$ & \#$\mathbf{Image}_{\mathbf{cls}}$ & $\mathbf{CER}_{\mathbf{e2e}}$ & \textbf{cMER} & \textbf{NED} & \textbf{LCS-F1} \\
\midrule
Without & 1,701 & 919,612 & 48.22 & 45.12 & 46.21 & 66.77 \\
With & 1,244 & 542,905 & 46.69 & 42.72 & 43.93 & 68.53 \\
\bottomrule
\end{tabular}
\label{tab:quality_ablation}
\end{table}

\subsection{Ablation Study on Fine-Tuning}
Table~\ref{tab:replay_ablation} presents the effects of fine-tuning the detector and classifier separately using NDL pseudo-labels at replay ratios of 0.00, 0.25, 0.50, and 0.75.
We also evaluated a configuration in which both components were fine-tuned with a replay ratio of 0.25 each.
Detector-only fine-tuning degraded performance across all four metrics relative to the base system at every replay ratio.
Fine-tuning the detector alone without replay increased $\mathrm{CER}_{\mathrm{e2e}}$ from 52.30\% to 71.62\% and decreased LCS-F1 from 64.54\% to 43.61\%.
Introducing source-domain replay improved all four metrics relative to fine-tuning on NDL pseudo-labels alone.
Among the detector-only configurations, a replay ratio of 0.25 yielded the best performance, with a $\mathrm{CER}_{\mathrm{e2e}}$ of 53.69\% and an LCS-F1 of 62.47\%.

In contrast, classifier-only fine-tuning improved all four metrics relative to the base system at every replay ratio.
$\mathrm{CER}_{\mathrm{e2e}}$ decreased from 52.30\% to 48.15\% without replay and to 47.80\% with a replay ratio of 0.25.
Among all configurations, classifier-only fine-tuning with a replay ratio of 0.25 achieved the lowest cMER and NED of 40.54\% and 42.09\%, respectively, and the highest LCS-F1 of 69.97\%.

Appendix~\ref{apx:ndl_error_breakdown} provides an analysis of substitution, deletion, and insertion errors across selected fine-tuning configurations.
Fine-tuning both components with a replay ratio of 0.25 achieved the lowest $\mathrm{CER}_{\mathrm{e2e}}$ of 46.69\%, a reduction of 5.61 percentage points relative to the base system and 1.11 percentage points relative to classifier-only fine-tuning at the same replay ratio.
However, compared with classifier-only fine-tuning, fine-tuning both components increased cMER and NED by 2.18 and 1.84 percentage points, respectively, while decreasing LCS-F1 by 1.44 percentage points.

\subsection{Ablation Study on Quality Filtering}
To assess the effect of quality filtering on end-to-end OCR performance, we compared two configurations with and without additional quality filtering.
Both configurations required an exact match between the number of candidate character bounding boxes and the reference character count.
The additional filters excluded text lines with potentially truncated strokes, irregular spacing between character boxes, weak region score responses, or unreliable transcription alignment.
For both configurations, we fine-tuned the detector and classifier with a replay ratio of 0.25 each and evaluated the resulting systems on the NDL test set.
As shown in Table~\ref{tab:quality_ablation}, quality filtering reduced $\mathrm{CER}_{\mathrm{e2e}}$ from 48.22\% to 46.69\%, a decrease of 1.53 percentage points.
It also reduced cMER and NED by 2.40 and 2.28 percentage points, respectively, to 42.72\% and 43.93\%.
LCS-F1 increased from 66.77\% to 68.53\%, a gain of 1.76 percentage points.
These results indicate that quality filtering improved transcription accuracy across all four evaluation metrics.

\section{Conclusion}
We presented KU\textsuperscript{2}OCR, a character-based OCR system for transcribing pages of historical Japanese books written in Kuzushiji.
The system combines character-level annotations from CODH and HI with line-level annotations from NDL.
To derive character-level supervision from NDL, we used the RSN to locate candidate characters and aligned the candidate boxes with the transcribed characters when their counts matched.
After quality filtering, this procedure yielded 542,905 pseudo-labeled character patches from 73,993 text lines for classifier fine-tuning and 1,244 page crops for detector fine-tuning.

We also proposed a training-free reading-order prediction algorithm that uses bounding-box geometry to identify text blocks and group characters into columns within each block.
Given ground-truth character bounding boxes, the proposed algorithm reduced mean reading-order $\mathrm{CER}_{\mathrm{order}}$ from 3.06\% with AdaCC to 1.93\% across five CODH folds.
On the NDL test set, fine-tuning the detector and classifier with a 0.25 source-domain replay ratio reduced $\mathrm{CER}_{\mathrm{e2e}}$ from 52.30\% to 46.69\%.
Compared with NDLkotenOCR-Lite and Honkoku-OCR, fine-tuned KU\textsuperscript{2}OCR reduced $\mathrm{CER}_{\mathrm{e2e}}$ by 25.43\% and 10.85\%, respectively, and mean CPU inference latency by 25.68\% and 98.32\%, respectively.
These results demonstrate that KU\textsuperscript{2}OCR achieved the lowest $\mathrm{CER}_{\mathrm{e2e}}$ and CPU inference latency among the evaluated OCR systems.

In future work, we will investigate fine-tuning KU\textsuperscript{2}OCR using only page-level transcriptions of historical Japanese books.
Specifically, we will explore methods to align page-level transcriptions with detected character bounding boxes and generate character-level pseudo-labels for fine-tuning both the detector and classifier without requiring manual character- or line-level annotations.

\section*{Limitations}
The NDL training and test sets are page-disjoint but not necessarily book-disjoint.
Consequently, the reported results do not establish generalization to unseen books.
Furthermore, we could not verify whether the training data for any of the baselines included pages from the NDL test set.
This uncertainty limits the extent to which the fairness of the comparison can be established.

The three CPU-based Kuzushiji OCR systems compared in Table~\ref{tab:ocr} are limited by their predefined sets of character classes.
For example, fine-tuned KU\textsuperscript{2}OCR supports 7,004 character classes whose labels belong to the Unicode general categories \texttt{Lo}, \texttt{Lm}, or \texttt{Nl}, whereas NDLkotenOCR-Lite supports 6,796.
Neither system can correctly recognize characters outside its supported set.
To extend character coverage, we are exploring VLMs for Kuzushiji OCR because their generative decoders can produce characters beyond these predefined sets.
However, as shown in Appendix~\ref{apx:vlm}, the evaluated VLMs, including GPT models~\cite{openaiModels} and Qwen3.5-2B-Kuzushiji-OCR~\cite{cijs2026kuzushiji}, were less accurate than fine-tuned KU\textsuperscript{2}OCR on the NDL test set when transcribing Kuzushiji directly from page images.

\begin{acks}
This work was supported by JSPS KAKENHI Grant Number JP25H01242 and JST SPRING Grant Number JPMJSP2110. 
Rui-Yang Ju was also supported by a Google PhD Fellowship.
\end{acks}

\begin{CJK}{UTF8}{min}
\bibliographystyle{ACM-Reference-Format}
\bibliography{main}
\end{CJK}

\appendix

\section{Direct Kuzushiji OCR with VLMs}
\label{apx:vlm}
We evaluated several GPT models~\cite{openaiModels} and Qwen3.5-2B-Kuzushiji-OCR~\cite{cijs2026kuzushiji} for direct Kuzushiji OCR on the NDL test set.
We accessed the GPT models via the Codex CLI and ran Qwen3.5-2B-Kuzushiji-OCR on a single NVIDIA RTX PRO 6000 GPU.
All models received the same Japanese prompt, which instructed them to preserve the original reading order and historical kana usage and to output only the transcribed text.
The prompt is provided below.

\textbf{Original Japanese prompt:}
\begin{CJK}{UTF8}{min}
画像内のくずし字の本文を、原文の読み順と歴史的仮名遣いを保って翻刻してください。
翻刻した本文のみを出力してください。
\end{CJK}

\textbf{English translation:}
Transcribe the Kuzushiji text in the image, preserving the original reading order and historical kana usage.
Output only the transcribed text.

Qwen3.5-2B-Kuzushiji-OCR is a variant of Qwen3.5-2B~\cite{qwen2026qwen35} fine-tuned on the NDL~\cite{ndl2024minhon} and Kaggle Kuzushiji datasets~\cite{kitamoto2020kaggle}.
Some pages in our NDL test set may also have been used for fine-tuning.
We used the model's default inference hyperparameters throughout the evaluation.
The model occasionally repeated the same string until it reached the maximum output length.
To address this issue, we adapted the repetition removal procedure proposed in~\cite{sasagawa2026evaluating}.
Specifically, if an output ended with at least ten consecutive occurrences of the same string, we retained only the first occurrence in that sequence.

As shown in Table~\ref{tab:gpt}, GPT-6.2-Sol performed best among the evaluated GPT models on all four metrics, achieving a $\mathrm{CER}_{\mathrm{e2e}}$ of 71.00\% and an LCS-F1 score of 51.37\%.
For Qwen3.5-2B-Kuzushiji-OCR, repetition removal reduced the $\mathrm{CER}_{\mathrm{e2e}}$ from 87.73\% to 59.94\% and increased the LCS-F1 score from 57.19\% to 65.38\%.
After this postprocessing step, the model outperformed all evaluated GPT models on all four metrics.

Nevertheless, fine-tuned KU\textsuperscript{2}OCR achieved the best performance, with a $\mathrm{CER}_{\mathrm{e2e}}$ of 46.69\% and an LCS-F1 score of 68.53\%.
Its $\mathrm{CER}_{\mathrm{e2e}}$ was 13.25 percentage points lower and its LCS-F1 score was 3.15 percentage points higher than those of the best-performing VLM.
These results highlight the limitations of the evaluated VLMs for direct Kuzushiji OCR.

\begin{table}[t]
\centering
\caption{Comparison of end-to-end OCR performance (\%) among GPT models~\cite{openaiModels}, Qwen3.5-2B-Kuzushiji-OCR~\cite{cijs2026kuzushiji}, and the proposed KU\textsuperscript{2}OCR on the NDL test set~\cite{ndl2024minhon}.
All GPT models were evaluated with reasoning effort set to \emph{Low}.
Results for Qwen3.5-2B-Kuzushiji-OCR are reported before (Raw) and after repetition removal (Removed).
The best value for each metric is \underline{underlined}.}
\setlength{\tabcolsep}{14.4pt}
\begin{tabular}{@{}llrrrr@{}}
\toprule
\textbf{Method} & \textbf{Reasoning} & $\mathbf{CER}_{\mathbf{e2e}}$ & \textbf{cMER} & \textbf{NED} & \textbf{LCS-F1} \\
\midrule
GPT-6.1-Terra & Low & 76.79 & 68.76 & 69.89 & 43.12 \\ 
GPT-6.1-Sol & Low & 81.13 & 69.84 & 71.07 & 40.26 \\ 
GPT-6.2-Sol & Low & 71.00 & 58.60 & 59.94 & 51.37 \\ 
GPT-6.2-Astra & Low & 83.55 & 64.33 & 65.51 & 45.03 \\ 
GPT-6.3-Astra & Low & 76.19 & 61.61 & 62.99 & 48.14 \\ 
\midrule
Qwen3.5-2B-Kuzushiji-OCR (Raw) & None & 87.73 & 55.69 & 56.84 & 57.19 \\
Qwen3.5-2B-Kuzushiji-OCR (Removed) & None & 59.94 & 46.31 & 47.49 & 65.38 \\
\midrule
KU\textsuperscript{2}OCR (Base) & -- & 52.30 & 47.37 & 48.73 & 64.54 \\
KU\textsuperscript{2}OCR (Fine-tuned) & -- & \underline{46.69} & \underline{42.72} & \underline{43.93} & \underline{68.53} \\
\bottomrule
\end{tabular}
\label{tab:gpt}
\end{table}

\section{Ground-Truth Character Region Heatmaps}
\label{apx:heatmap_gt}
\begin{figure}[t]
\centering
\includegraphics[width=\linewidth]{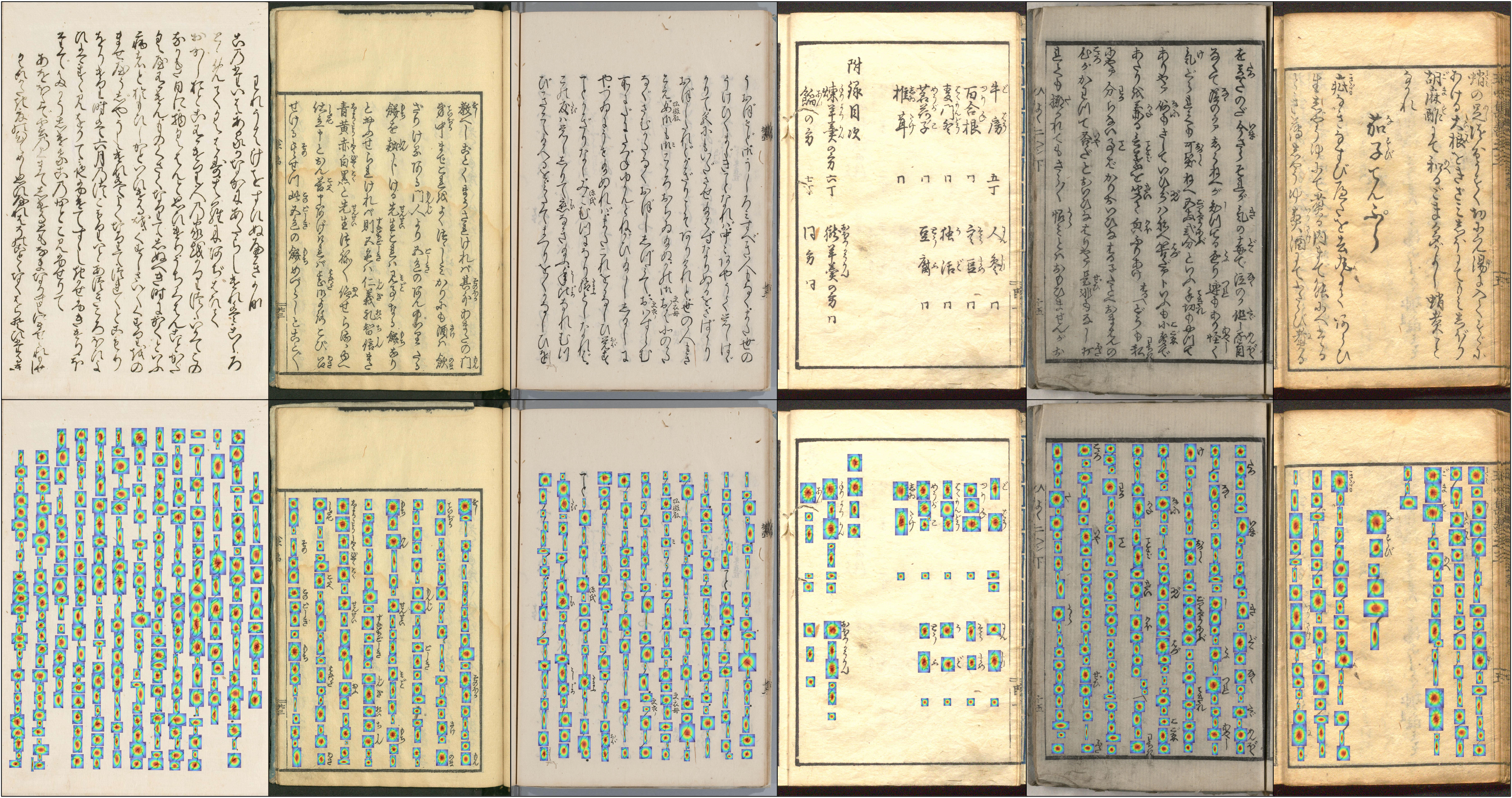}
\caption{Ground-truth Gaussian heatmaps generated from CODH character bounding boxes.
The top row shows the original page images, and the bottom row shows the corresponding heatmaps overlaid on the same images.}
\label{fig:heatmap_gt}
\end{figure}

Fig.~\ref{fig:heatmap_gt} presents examples of the Gaussian target heatmaps used to train the RSN.
We generated each heatmap directly from the CODH character bounding-box annotations by placing a two-dimensional Gaussian at the center of each bounding box.
The Gaussian response peaks at the character center and decreases toward the box boundaries, with its spatial extent determined by the size and aspect ratio of the bounding box.
The examples illustrate how the target heatmaps reflect variations in page layout, from densely spaced vertical columns on the first page to widely separated groups of characters on the fourth.

\section{Training Epoch Selection for Character Detection}
\label{apx:det}
\begin{figure}[t]
\centering
\includegraphics[width=\linewidth]{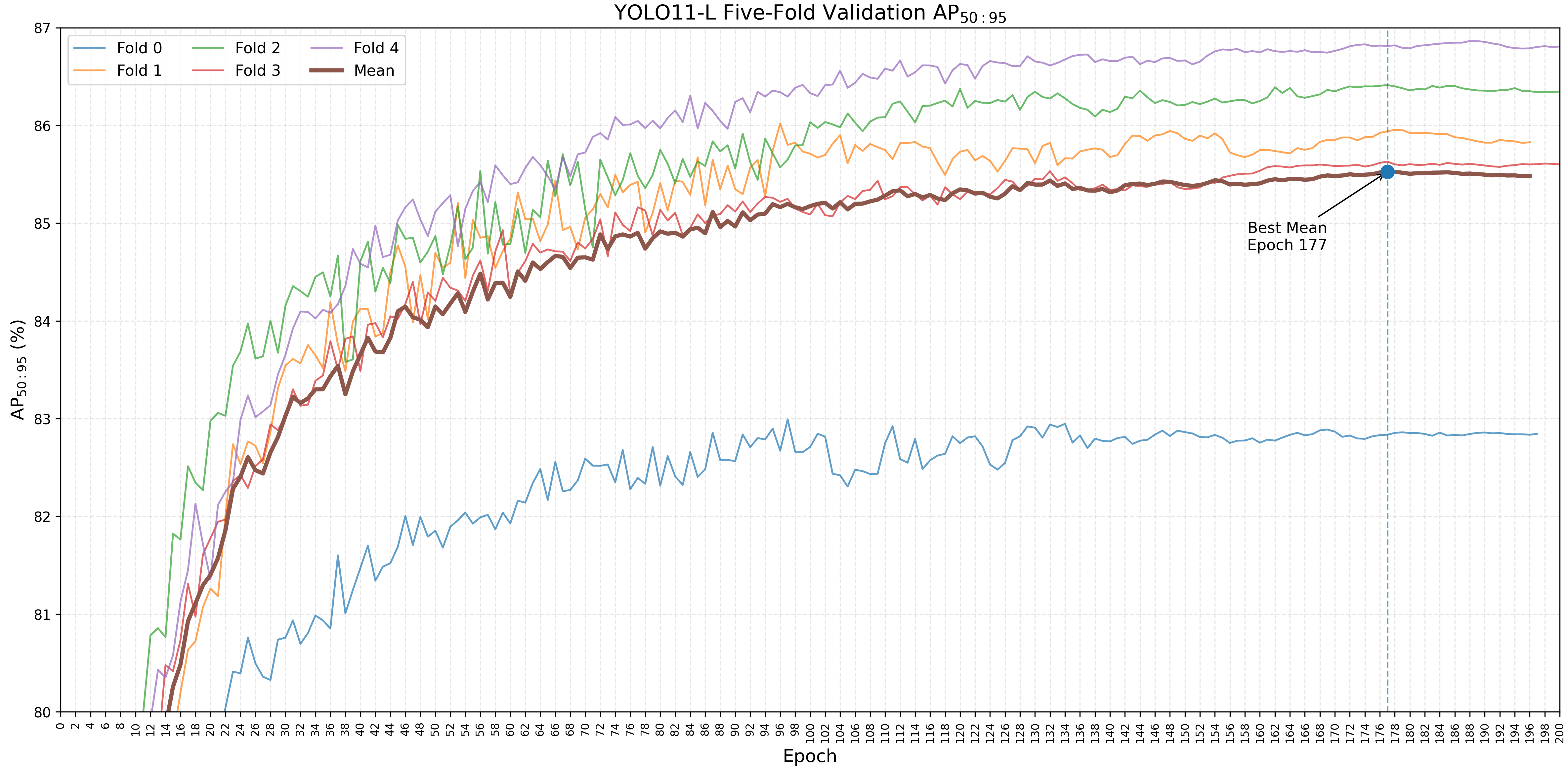}
\caption{Validation $\mathrm{AP}_{50:95}$ across training epochs for YOLO11-L on the five CODH folds, with a maximum of 300 detections per image and a confidence threshold of 0.001 during training.
The dashed line marks epoch 177, at which the mean validation $\mathrm{AP}_{50:95}$ peaked.}
\label{fig:epoch_det}
\end{figure}

To determine the number of training epochs for the base YOLO11-L~\cite{jocher2024yolo11} detector, we computed the unweighted mean validation $\mathrm{AP}_{50:95}$ across the five CODH~\cite{codh2019japanese} folds at each epoch completed by all five runs.
As shown in Fig.~\ref{fig:epoch_det}, the mean validation $\mathrm{AP}_{50:95}$ increased rapidly during the early stages of training, reaching approximately 84.0\% at epoch 50 and 85.2\% at epoch 100.
Subsequent improvements were more gradual, with the mean peaking at approximately 85.5\% at epoch 177.
At this epoch, validation $\mathrm{AP}_{50:95}$ ranged from approximately 82.8\% for Fold~0 to 86.8\% for Fold~4.
We therefore trained the base detector on all 5,409 retained CODH pages for 177 epochs.

\begin{figure}[t]
\centering
\includegraphics[width=\linewidth]{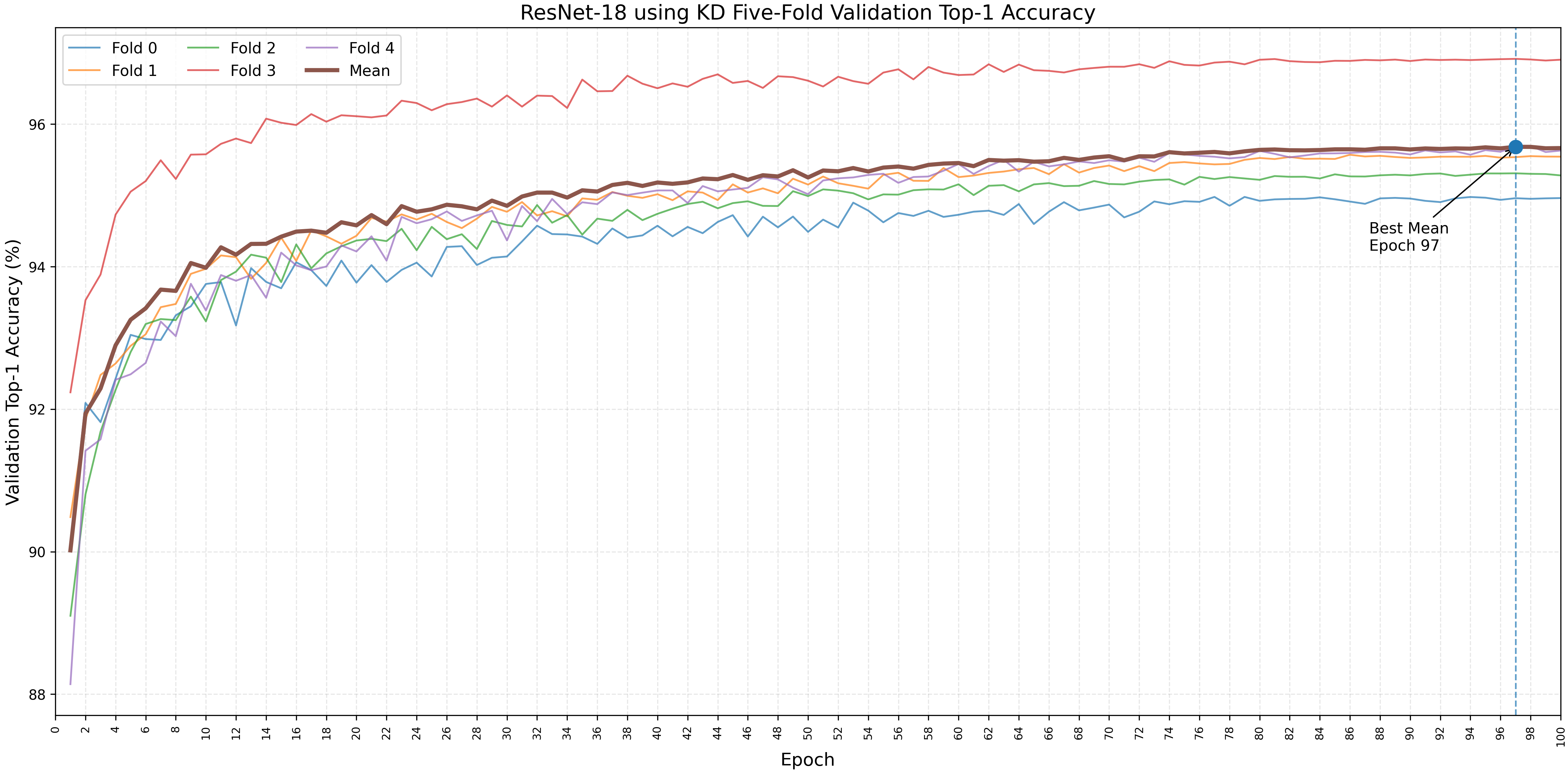}
\caption{Validation top-1 accuracy by epoch for the ResNet-18 character classifier trained with KD on the CODH dataset~\cite{codh2019japanese}.
The dashed line marks epoch 97, at which the mean validation top-1 accuracy peaked.}
\label{fig:epoch_cls}
\end{figure}

\section{Training Epoch Selection for Character Classification}
\label{apx:cls}
To determine the number of training epochs for the base ResNet-18~\cite{he2016deep} classifier, we computed the mean validation top-1 accuracy across the five CODH folds at each epoch of KD training.
As shown in Fig.~\ref{fig:epoch_cls}, the mean validation top-1 accuracy increased from approximately 90.0\% at epoch 1 to 94.0\% at epoch 10.
Subsequent improvements were more gradual, with little variation over the final 20 epochs.
The mean peaked at 95.68\% at epoch 97.
At epoch 97, validation top-1 accuracy ranged from approximately 95.0\% for Fold~0 to 96.9\% for Fold~3.
We therefore trained the base classifier on character patches from both CODH and HI for 97 epochs.

\section{Additional Comparison of Kuzushiji Character Classifiers}
\label{apx:cls_comparison}
Table~\ref{tab:classifier_comparison} compares Soramaru~\cite{hashimoto2026soramaru} with the fine-tuned character classifier used in KU\textsuperscript{2}OCR on the HI dataset.
Since both classifiers were trained on HI data and the evaluation set was not held out from KU\textsuperscript2OCR training, this comparison does not establish generalization to unseen character patches or unseen datasets.
Our classifier achieved top-1 and top-5 accuracies of 98.81\% and 99.91\%, exceeding those of Soramaru by 4.64 and 1.83 percentage points, respectively.

Our classifier has 14.79 million parameters and requires 0.303 GFLOPs for a $64 \times 64$-pixel input, whereas Soramaru has 30.64 million parameters and requires 26.19 GFLOPs for a $384 \times 384$-pixel input.
On the same Intel Core i5-11600K CPU, our classifier achieved an inference latency of 4.42~ms using OpenVINO, compared with 235.48~ms for Soramaru using ONNX Runtime, corresponding to a $53.3\times$ speedup under their respective inference configurations.

\begin{figure}[t]
\centering
\includegraphics[width=\linewidth]{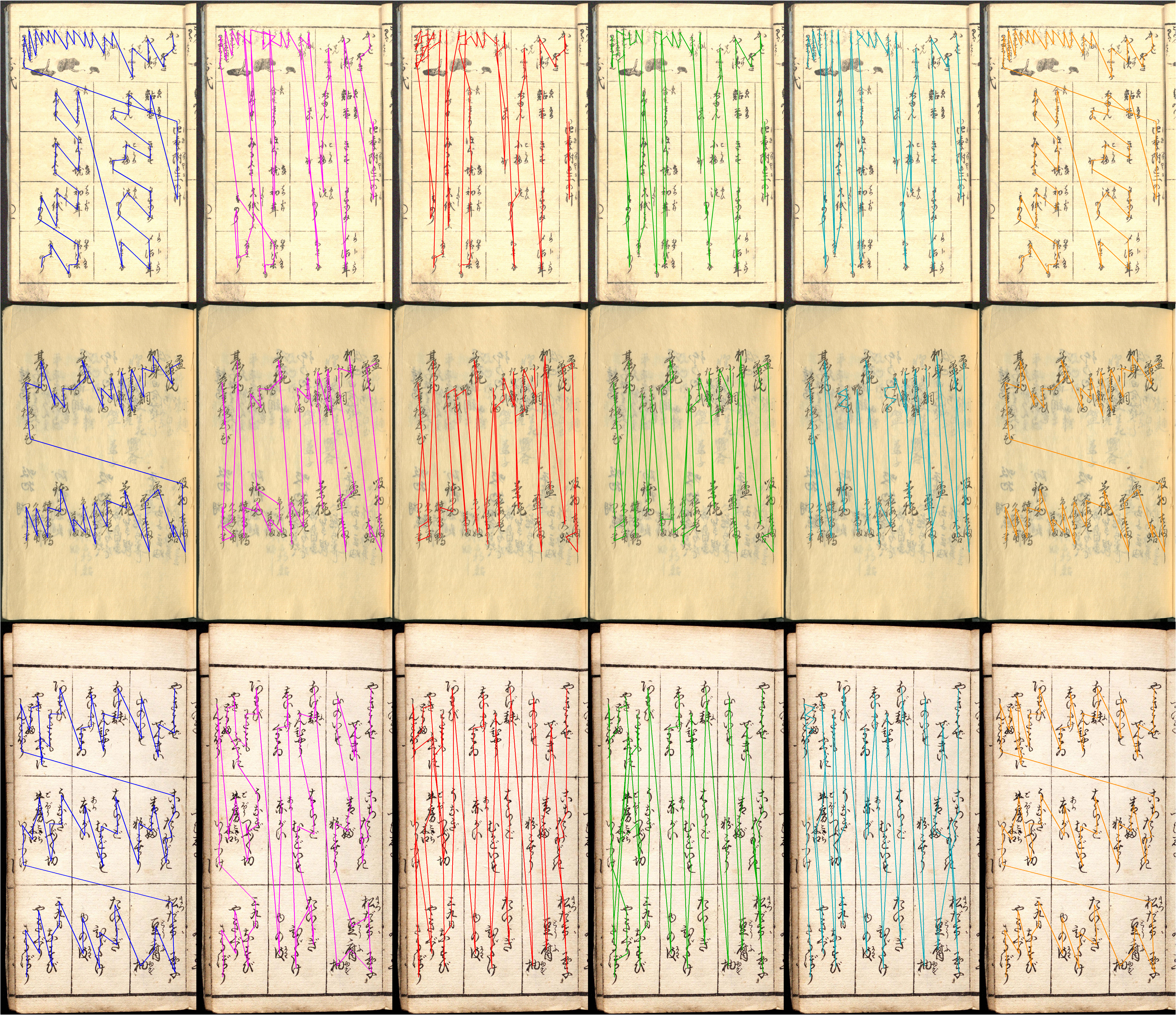}
\caption{Qualitative comparison of reading-order predictions on three pages with distinct layouts.
From left to right, the columns show the reference reading order (\textcolor{Blue}{blue}) and the predictions of Deep-AR (\textcolor{Magenta}{magenta}), Simple-Rules (\textcolor{Red}{red}), Adaptive-Rules (\textcolor{Green}{green}), AdaCC (\textcolor{Cyan}{cyan}), and our method (\textcolor{Orange}{orange}).
Each colored line connects consecutive characters in the corresponding reading order.}
\label{fig:order}
\end{figure}

\begin{table}[t]
\centering
\caption{Comparison of Soramaru and the fine-tuned KU\textsuperscript{2}OCR classifier on the HI dataset~\cite{hi2023kuzushiji}.
Parameter counts and FLOPs are reported in millions and billions, respectively.
Inference latency was measured in milliseconds on an Intel Core i5-11600K CPU.}
\label{tab:classifier_comparison}
\setlength{\tabcolsep}{4.1pt}
\begin{tabular}{@{}lllrrrrrr@{}}
\toprule
\textbf{Classifier} & \textbf{Backbone} & \textbf{Inference Engine} & \textbf{Params} & \textbf{GFLOPs} & \textbf{Input Size} & \textbf{Latency} & \textbf{Top-1} & \textbf{Top-5} \\
\midrule
Soramaru~\cite{hashimoto2026soramaru} & ConvNeXt-Tiny & ONNX Runtime & 30.64 & 26.19 & $384\times384$ & 235.48 & 94.17 & 98.08 \\
Ours & ResNet-18 & OpenVINO & 14.79 & 0.303 & $64\times64$ & 4.42 & 98.81 & 99.91 \\
\bottomrule
\end{tabular}
\end{table}

\section{Qualitative Comparison of Reading-Order Predictions}
\label{apx:order}
Fig.~\ref{fig:order} illustrates how the five methods handle different page layouts.
In the top example, the reference reading order proceeds through the upper text block before continuing to the entries below.
All four baselines repeatedly cross the horizontal dividers, whereas our method preserves the reference reading order both within and across text blocks.

In the middle example, a wide horizontal gap separates two blocks of vertical text.
All four baselines cross this gap multiple times.
Our method follows the reference reading order through the upper text block before proceeding from the leftmost column of the upper block to the rightmost column of the lower block.
In the bottom example, horizontal rules divide the text into three bands.
All four baselines incorrectly connect vertically aligned characters across these rules.
Our method orders the columns from right to left within each band and the bands from top to bottom.

\begin{table}[t]
\centering
\caption{Breakdown of OCR errors (in \%) on the NDL test set across fine-tuning configurations and replay ratios. 
\emph{S}, \emph{D}, and \emph{I} denote substitutions, deletions, and insertions; \emph{Ref} and \emph{Pred} denote the total reference and predicted character counts, respectively.}
\label{tab:ndl_error_breakdown}
\setlength{\tabcolsep}{18.2pt}
\begin{tabular}{@{}llrrrrr@{}}
\toprule
\textbf{Fine-Tuning} & \textbf{Replay} & $\mathbf{CER}_{\mathbf{e2e}}$ & \textbf{S/Ref} & \textbf{D/Ref} & \textbf{I/Ref} & \textbf{Pred/Ref} \\
\midrule
Base            & --    & 52.30 & 16.57 & 25.31 & 10.42 & 85.11 \\
Detector-only   & 0.00  & 71.62 & \underline{7.16} & 63.17 & \underline{1.28} & 38.11 \\
Detector-only   & 0.25  & 53.69 & 13.17 & 34.09 & 6.42 & 72.32 \\
Classifier-only & 0.00  & 48.15 & 16.80 & 13.80 & 17.55 & \underline{103.75} \\
Classifier-only & 0.25  & 47.80 & 16.56 & \underline{13.32} & 17.92 & 104.60 \\
Both            & 0.25  & \underline{46.69} & 14.42 & 22.98 & 9.29 & 86.31 \\
\bottomrule
\end{tabular}
\end{table}

\section{End-to-End OCR Error Analysis}
\label{apx:ndl_error_breakdown}
Table~\ref{tab:ndl_error_breakdown} reports the substitution, deletion, and insertion rates for selected fine-tuning configurations on the NDL test set.
Each rate is normalized by the total number of reference characters.
Deletions were the most frequent type of error in the base system, accounting for 25.31\% of the reference characters.
Detector-only fine-tuning without replay increased the deletion rate to 63.17\%.
The number of predicted characters fell to 38.11\% of the reference character count, and $\mathrm{CER}_{\mathrm{e2e}}$ increased from 52.30\% to 71.62\%.
Introducing a replay ratio of 0.25 reduced the deletion rate to 34.09\% and $\mathrm{CER}_{\mathrm{e2e}}$ to 53.69\%, which remained 1.39 percentage points above the base system's $\mathrm{CER}_{\mathrm{e2e}}$.

Classifier-only fine-tuning without replay achieved a $\mathrm{CER}_{\mathrm{e2e}}$ of 48.15\%, with deletion and insertion rates of 13.80\% and 17.55\%, respectively.
With a replay ratio of 0.25, classifier-only fine-tuning yielded a $\mathrm{CER}_{\mathrm{e2e}}$ of 47.80\% and the lowest deletion rate of 13.32\% and the highest insertion rate of 17.92\% among the configurations.
The predicted character counts exceeded the reference count by 3.75\% and 4.60\%, respectively.
Fine-tuning both components with a replay ratio of 0.25 achieved the lowest $\mathrm{CER}_{\mathrm{e2e}}$ of 46.69\%.
Compared with classifier-only fine-tuning at the same replay ratio, fine-tuning both components increased the deletion rate by 9.66 percentage points but reduced the insertion and substitution rates by 8.63 and 2.14 percentage points, respectively.
These reductions outweighed the increase in deletions, yielding $\mathrm{CER}_{\mathrm{e2e}}$ reductions of 1.11 percentage points relative to classifier-only fine-tuning at the same replay ratio and 5.61 percentage points relative to the base system.

\end{document}